\pdfoutput=1
\documentclass[letterpaper]{article}
\usepackage{aaai2027}
\nocopyright
\usepackage[hyphens]{url}
\usepackage{graphicx}
\usepackage{natbib}
\usepackage{caption}
\usepackage{multirow}
\usepackage{amsmath}
\usepackage[most]{tcolorbox}
\usepackage{fvextra}
\usepackage{booktabs}

\newtcolorbox{promptbox}[1]{
  enhanced,
  colback=white,
  colframe=black,
  coltitle=white,
  colbacktitle=black,
  title=#1,
  fonttitle=\bfseries,
  arc=1.5mm,
  boxrule=0.7pt,
  left=2mm,
  right=2mm,
  top=1mm,
  bottom=1mm
}

\DefineVerbatimEnvironment{PromptText}{Verbatim}{
  fontsize=\small,
  breaklines=true,
  breakanywhere=true,
  obeytabs=true
}

\title{Constraint Lifecycle Tracking for Multi-Turn Instruction Following in \\ Large Language Models}

\author{
    Yujie Feng\textsuperscript{\rm 1},
    Yueheng Sun\textsuperscript{\rm 1},
    Wei Yu\textsuperscript{\rm 2},
    Qiyao Peng\textsuperscript{\rm 1,\rm 3}\corresponding
}
\affiliations{
    \textsuperscript{\rm 1}Tianjin University, Tianjin, China\\
    \textsuperscript{\rm 2}Zhejiang Yuexiu University, Shaoxing, China\\
    \textsuperscript{\rm 3}State Key Laboratory of Synthetic Biology, Frontiers Research Institute for Synthetic Biology, Tianjin University, China\\
    \{yjfeng, yhs, qypeng\}@tju.edu.cn, weiyu@zyufl.edu.cn
}

\begin{document}

\maketitle

\begin{abstract}
Multi-turn instruction following is essential for reliable LLM-based assistants.
However, when user requirements persist, change, or cease to apply across dialogue
turns and topics, an assistant must determine which historical constraints remain
valid for the current response. Existing methods often rely on concatenated history,
retrieved context, or turn-level relations, leaving the validity of historical
requirements to implicit model inference. As a result, LLMs may overlook long-distance
constraints, incorrectly follow obsolete instructions, or inherit constraints from
unrelated topics.
We therefore formulate multi-turn
instruction following as a constraint lifecycle tracking problem and propose
\textsc{CLIF}, a training-free framework that explicitly tracks each constraint's topic
scope and lifecycle state, enabling response generation to be guided by
the currently applicable constraints.
\textsc{CLIF} consists of three key modules: (1) Turn-level Semantic Parsing, which
extracts turn-level semantic signals and normalizes constraint mentions;
(2) Topic-aware Constraint State Tracking, which maintains a constraint state graph
and updates evolving constraints across topic branches; and
(3) Contract-guided Response Refinement, which compiles the current constraint state
into an Active Contract for response generation, verification, and targeted repair.
Extensive experiments across multiple LLM backbones on the challenging EvolIF
benchmark show that \textsc{CLIF}
consistently improves instruction-following performance and outperforms existing methods, with notable gains in long-horizon stability
and failure recovery.
\end{abstract}

\section{Introduction}

Large language models (LLMs) are widely used to build conversational agents
that let users ask questions and work through tasks in natural language over
multiple turns~\cite{intro_Dialoguesurvey,2023judging,intro_WildChat}. In real-world scenarios, users rarely provide all requirements in a single, fully specified prompt. Instead, they often refine goals, add requirements, revise previous preferences, or return to earlier topics as the conversation progresses~\cite{intro_survy1,llmGetLost}. This makes multi-turn instruction following crucial for reliable LLM-based assistants.

\begin{figure}[t]
\centering
\includegraphics[width=\columnwidth]{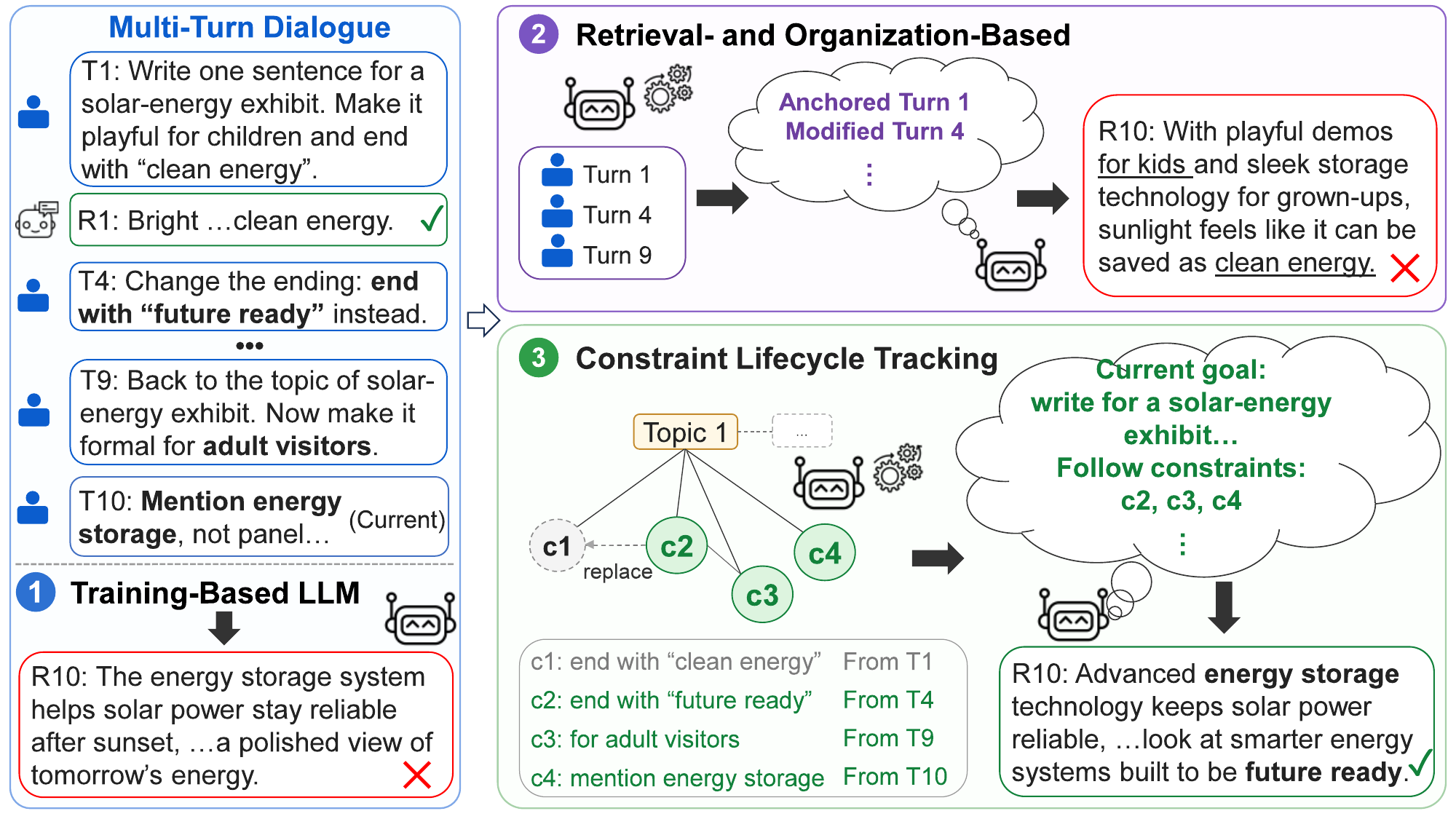}
\caption{Comparison of training-based LLM, turn-level retrieval-and-organization, and our proposed constraint lifecycle tracking approach for multi-turn instruction following.}
\label{fig:intro_overview}
\end{figure}
Current LLMs can still struggle to maintain consistent instruction following throughout
multi-turn interactions~\cite{2024multiif}. When relevant information is
distributed across turns, models may over-rely on earlier context or struggle to
recover from previous errors~\cite{llmGetLost}. These difficulties become especially
pronounced in conversations involving long-range dependencies, interleaved topics,
structural transitions, and accumulated constraints~\cite{mt-eval,
2024mt101,evolif}. These observations suggest that, beyond the need to process longer context, multi-turn instruction following also involves the challenge of maintaining the evolving state of user requirements.

However, not every instruction issued in earlier turns of a multi-turn dialogue
should be followed indefinitely. A constraint may persist across several turns or
apply only to a particular topic, and a later user utterance may also replace or
explicitly revoke it~\cite{structflowbench,evolif,jiang2024followbench}. For instance, a user might first ask the assistant to answer in bullet points, later switch the output
format to JSON, and then go back to an earlier writing task that had its own style
requirement. Without an explicit representation of constraint validity, models must infer
from the dialogue which historical requirements still apply to the current
request. They may overlook a valid constraint introduced many turns earlier
or continue to follow an obsolete one~\cite{llmGetLost}. We therefore ask: how can an LLM identify the
constraints that remain active within the current topic and should guide its
current response?

Existing approaches only partially address this challenge. Instruction tuning
and multi-turn data construction can improve the ability of LLMs to use
dialogue context~\cite{2024parrot,intro_WildChat,dong2025self}, but require
costly data collection or model optimization and remain vulnerable to
long-range dependencies~\cite{llmGetLost}. Memory- and retrieval-based
methods~\cite{2025amem,2024memorybank} can surface relevant historical
information, yet do not indicate whether retrieved requirements remain valid
for the current response. Graph-based methods and state-update prompting~\cite{2026graphif,2026stateupdate,structflowbench} further organize dialogue
history, but mainly capture turn-level relations or coarse dialogue states
rather than changes to individual constraints. As illustrated in
Figure~\ref{fig:intro_overview}, when new requirements are introduced or the
dialogue switches between topics, existing methods may propagate historical
constraints without distinguishing whether they remain active for the current
topic. This can cause obsolete requirements to be incorrectly inherited or
still-valid topic-specific constraints to be overlooked, motivating explicit
constraint lifecycle tracking.

To alleviate the above challenges, as illustrated in Figure~\ref{fig:intro_overview}, we formulate multi-turn instruction following with evolving user requirements as a constraint lifecycle tracking problem. Each user constraint is associated
with a particular topic branch and has its own state. We update this
state explicitly as the dialogue progresses, so the model does not
have to infer it from the entire dialogue history at each turn.
A constraint may remain active across turns, be superseded by a later
requirement, or be explicitly revoked by the user. When generating a
response, the model should follow only constraints that are still
valid and apply to the current topic. This reduces interference from
obsolete requirements and from those that belong to other topics.

Building on this formulation, we propose \textsc{CLIF}, a training-free
framework that explicitly manages the full constraint lifecycle in multi-turn
instruction following with three cooperating modules.
First, Turn-level Semantic Parsing identifies topic transitions, the core task,
raw constraint mentions, and inline evidence from the current utterance, and
then normalizes the extracted constraints into structured representations.
The parser interprets the surface utterance and abstracts its constraints
in separate stages. This allows us to align newly introduced constraints
with related historical constraints before updating their lifecycle states.
Second, Topic-aware Constraint State Tracking grounds the profiled constraints
in the relevant topic branch, compares them with the existing constraint state,
and updates the constraint state graph through lifecycle operations such as
add, replace, remove, and keep. The graph records whether each constraint
persists, changes, or ceases to apply across turns. This keeps the instruction
state up to date and prevents obsolete or topic-irrelevant requirements from
affecting the model's current response.
Third, inspired by recent verification-and-refinement methods for complex
constraint following~\cite{2025-DVR,2024-DeCRIM,madaan2023self},
Contract-guided Response Refinement retrieves the currently valid constraints
and relevant contextual information from the updated constraint state graph and
compiles them into a contract. Guided by this contract, the module generates an
initial response, verifies it against the active constraints, and performs
targeted repair when violations are detected.

Our contributions are summarized as follows:

\textbf{(1) }We propose \textsc{CLIF}, a training-free framework that can be used
with any LLM backbone. By modeling multi-turn instruction following as a constraint lifecycle tracking problem, \textsc{CLIF} explicitly tracks users' evolving requirements across turns, thereby improving the multi-turn instruction-following ability of LLMs.

\textbf{(2) }We design three core modules for constraint lifecycle tracking.
Turn-level Semantic Parsing separates surface-level utterance understanding from
constraint abstraction;
Topic-aware Constraint State Tracking links constraints to topic branches and
follows how their validity changes over dialogue turns; and Contract-guided
Response Refinement compiles currently valid constraints into a contract that
guides response generation and violation repair.

\textbf{(3) }Extensive experiments on EvolIF across multiple LLM backbones show
that \textsc{CLIF} consistently outperforms existing inference-time
enhancement methods and enables smaller-parameter backbones to match or surpass
several substantially larger models.

\section{Related Work}

\begin{figure*}[t]
\centering
\includegraphics[width=0.99\textwidth]{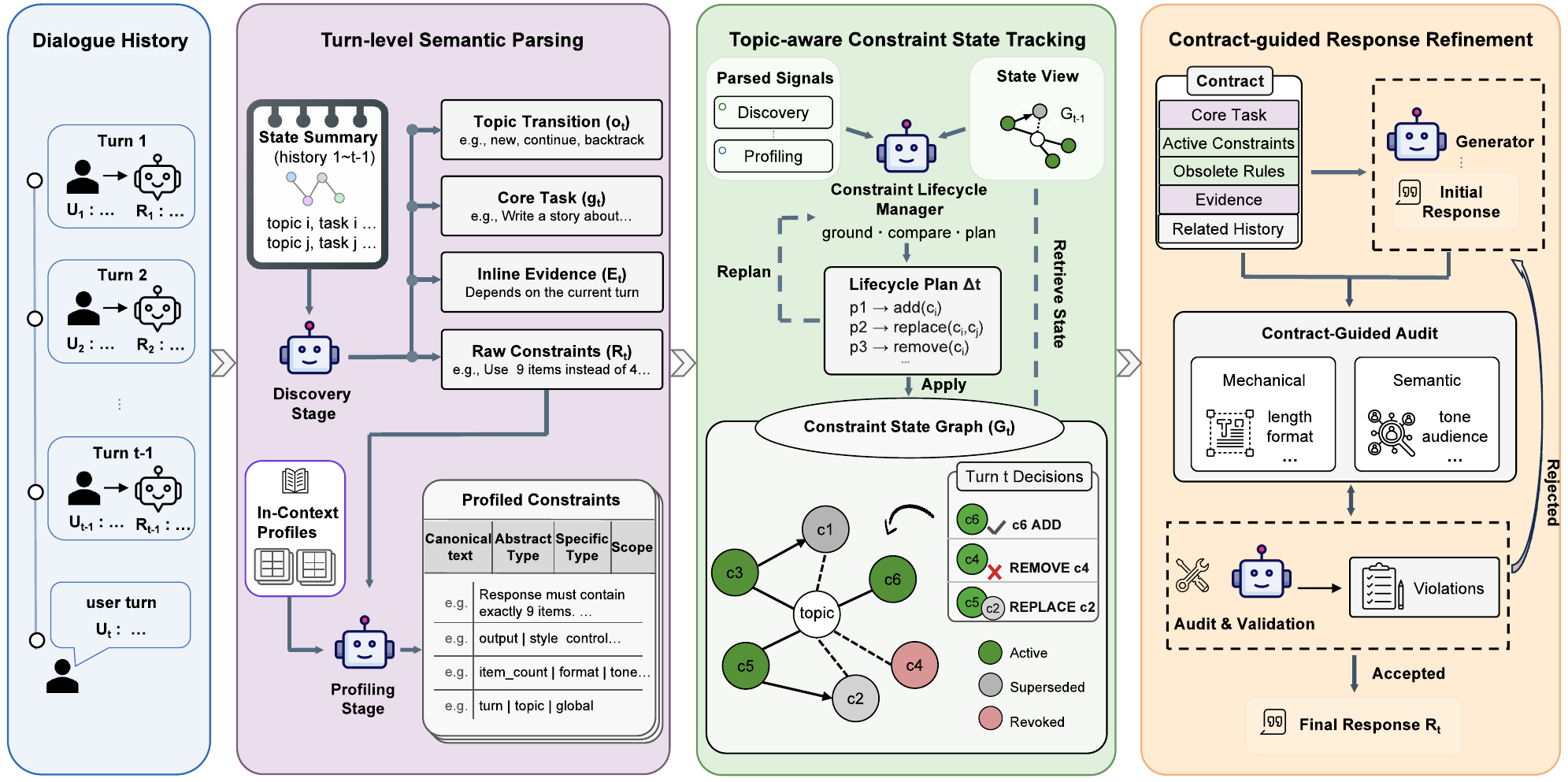}
\caption{Overview of \textsc{CLIF}. Given a multi-turn dialogue history, \textsc{CLIF} first parses turn-level signals and profiles raw constraints. It then performs topic-aware lifecycle tracking to maintain the current constraint state. Finally, the framework compiles a contract to guide response generation and targeted refinement.}
\label{fig:main_pic}
\end{figure*}

\paragraph{Training-based Methods for LLMs.}
Prior work improves multi-turn instruction following primarily through training on curated multi-turn dialogue data. 
Data construction methods range from synthetic instructional conversations~\cite{2023UltraChat}, real-world interaction logs~\cite{intro_WildChat}, and user-simulator-based generation~\cite{2024parrot} to verifiable on-policy data synthesis~\cite{dong2025self}.
Model training on such data via SFT or preference optimization~\cite{2024parrot} improves general conversational ability. However, these methods typically rely on the model's implicit reasoning over dialogue history and incur substantial costs for data construction and training.

\paragraph{Memory- and Graph-Based Inference Enhancement.}
At inference, another line of work enhances long-context and multi-turn reasoning without retraining. Memory-augmented methods~\cite{2025amem,2026gam,2024memorybank,ong2025towards} store and retrieve dialogue history so that context can be carried over long conversations, but what they retrieve may miss the information that actually matters or bring in distracting content. 
LLM-based knowledge graph construction methods~\cite{liu2026agentskg}
transform unstructured text into structured knowledge representations.
Graph-based retrieval methods~\cite{2025graphrag,2025lightrag,gutierrez2024hipporag,zhu2025knowledge} further improve context acquisition by organizing external documents into structured graphs and retrieving information over graph structures. Graph-based reasoning methods~\cite{2024KGP,2024ToG,2024graphreader,luo2024reasoning,liu2026beyond} use LLMs to traverse graphs or explore nodes for multi-hop reasoning over external knowledge or long documents. However, these methods are mainly designed for document-centric question answering. For multi-turn instruction following, GraphIF~\cite{2026graphif} explicitly models inter-turn semantic relations as directed graphs to identify relevant dialogue turns. Nevertheless, such turn-level relations remain relatively coarse-grained and cannot effectively capture the lifecycle of evolving user constraints.

\paragraph{Constraint-aware Instruction Following.}
A separate line of research studies how LLMs can follow complex
instructions with multiple constraints. These methods~\cite{2025-DVR,2024-DeCRIM}
decompose complex instructions, verify generated responses against the
decomposed constraints, and refine responses based on verification feedback.
They demonstrate the value of explicit constraint verification and refinement,
but mainly target single-turn settings where all constraints are provided at once.

\section{Preliminary}

\paragraph{Multi-turn Instruction Following with Evolving Constraints.}
Let a multi-turn dialogue at turn $t$ be denoted as
$H_t=\{(u_1,y_1),\ldots,(u_{t-1},y_{t-1}),u_t\}$,
where $u_i$ is a user utterance and $y_i$ is the assistant response.
In multi-turn instruction following, the assistant must answer the current
utterance $u_t$ while respecting the instructions that remain valid from
previous turns. We distinguish the \emph{core task} from \emph{constraints}.
The core task specifies what the user wants to obtain, e.g., writing,
summarizing, or answering. A constraint specifies how the response should be
produced, such as format, length, content boundaries,
style, reasoning behavior, or grounding source.

In a multi-turn dialogue, earlier constraints do not always remain applicable.
A constraint may persist across turns or apply only within a particular topic.
Later revisions by the user can invalidate it.
The key question is which constraints remain valid in the current dialogue context.

\paragraph{Constraint State Graph.}
We define the constraint state graph as
$\mathcal{G}_t=(\mathcal{B}_t,\mathcal{C}_t,\mathcal{E}_t)$.
The graph explicitly represents how the constraint state of a dialogue evolves up
to turn $t$.
$\mathcal{B}_t$ is the set of topic branches. Each branch corresponds to a coherent
user task or discussion thread.
The set $\mathcal{C}_t$ contains the constraint nodes extracted from user
utterances.
$\mathcal{E}_t$ represents the graph relations. These include topic--constraint
edges that link constraints to the branches where they apply and
constraint--constraint edges that capture lifecycle relations such as replacement,
revocation, or reaffirmation.

A branch may contain both an earlier requirement and its replacement. The
constraints that remain active and apply to the current branch form the instruction
state that guides the response at turn $t$.

\section{Methodology}
In this section, we present \textsc{CLIF}, a framework for multi-turn instruction
following based on explicit constraint-state modeling. As shown in
Figure~\ref{fig:main_pic}, \textsc{CLIF} consists of three modules:
(1) Turn-level Semantic Parsing, which decomposes each user turn into precise semantic signals; 
(2) Topic-aware Constraint State Tracking, which updates a topic-indexed constraint graph through lifecycle operations; and (3) Contract-guided Response Refinement, which compiles the
current graph state into a contract for response generation and audit-guided repair.

\subsection{Turn-level Semantic Parsing}

\textsc{CLIF} first converts the current user utterance into a structured
representation for the state tracker.
The LLM-based parser takes the utterance $u_t$ and a compact textual summary
\(s_{t-1}\) of the previous constraint state graph as input.
The summary lists active topic branches and a bounded number of references to
active constraints.
The parser's two stages, discovery and profiling, separate the user's core task,
newly mentioned constraints, topic transitions, and inline evidence.

The discovery stage identifies the current turn's semantic role
by asking an LLM whether the user is starting a new topic,
continuing the current one, or returning to an earlier topic.
The model also extracts the core task, raw constraint spans,
and evidence spans from the utterance:
\begin{equation}
d_t = \mathrm{LLM}^{\mathrm{disc}}(u_t, s_{t-1}),
\end{equation}
where \(d_t=(o_t,g_t,\mathcal{R}_t,E_t)\), \(o_t\) denotes the topic
transition signal, \(g_t\) is the core task summary, \(\mathcal{R}_t\) is the set
of raw constraints mentioned in the current turn, and \(E_t\) contains inline
evidence such as provided source text.

The profiling stage maps open-ended constraints expressed in natural language to a
constraint state space the tracker can maintain.
Each raw constraint is assigned an abstract semantic category and a fine-grained
type from a hierarchical constraint taxonomy.
The lightweight target-topic context $\Gamma_{t-1}$ summarizes the target topic and
related demonstration constraints. We prompt an LLM with the discovery output and
this context to obtain profiled constraint candidates:
\begin{equation}
P_t = \mathrm{LLM}^{\mathrm{prof}}(u_t, d_t, \Gamma_{t-1}).
\end{equation}
Each element of $P_t$ contains a canonicalized constraint description, type information, and scope (\textit{turn}-only, \textit{topic}-local, or \textit{global} across branches). Specifically, we organize constraint types into top-level abstract categories (e.g., \textit{output}, \textit{content}, and \textit{style control}) and fine-grained specific types (e.g., \textit{format}, \textit{grounding}, or \textit{audience}). This hierarchical constraint type design effectively standardizes diverse and open-ended user requirements, facilitating the lifecycle management of constraints. Detailed definitions of constraint types and parser prompts are provided in Appendices A and F.

\subsection{Topic-aware Constraint State Tracking}

The parsed turn is then grounded in the constraint state graph. \textsc{CLIF} retrieves
a topic-conditioned state view from the previous graph according to the topic
transition signal and goal parsed from the current utterance:
\begin{equation}
(b_t, S_{t-1}^{b_t}) = \mathrm{Retrieve}(o_t, g_t, \mathcal{G}_{t-1}).
\end{equation}
Here, $\mathrm{Retrieve}$ resolves the target branch $b_t$ from $o_t$ by creating a new branch (\textit{new}), keeping the current branch (\textit{continue}), or restoring a persisted prior branch (\textit{backtrack}), and returns its local state view $S_{t-1}^{b_t}$ of active and recently inactive constraints. Maintaining persistent branch-local states reduces cross-topic contamination across interleaved tasks.

The lifecycle manager in \textsc{CLIF} uses the profiled candidates $P_t$ from the
current turn to produce an explicit update plan:
\begin{equation}
\hat{\Delta}_t
=
\mathrm{LLM}^{\mathrm{life}}(u_t, b_t, S_{t-1}^{b_t}, P_t).
\end{equation}
Each decision in $\hat{\Delta}_t$ is represented as a tuple
$(p_i, op_i, T_i)$, where $p_i \in P_t$, $op_i \in
\{\textsc{Add}, \textsc{Replace}, \textsc{Remove}, \textsc{Keep}\}$, and
$T_i$ denotes the historical constraint nodes targeted by the operation.
The operations map to the lifecycle attributes of constraint nodes.
\textsc{Add} creates a new node for $p_i$ and sets its status to \textit{active}.
\textsc{Replace} marks the target nodes $T_i$ as \textit{superseded} by updating
their expiration boundaries and activates $p_i$ to inherit and modify their
semantic roles.
\textsc{Remove} explicitly marks $T_i$ as \textit{revoked}, ending their lifecycle.
When the user simply reaffirms an existing rule, \textsc{Keep} preserves the
\textit{active} status of $T_i$.

Before committing the plan to the graph, \textsc{CLIF} performs a plan validation step:
\begin{equation}
v_t = \mathrm{Validate}(\hat{\Delta}_t, S_{t-1}^{b_t}, P_t).
\end{equation}
The validator checks the proposed plan $\hat{\Delta}_t$ for candidate coverage, target node activity and scope, and type compatibility, mitigating error propagation across turns. When validation fails, the report $v_t$ is returned to the lifecycle manager for bounded revision until validation passes or the attempt limit is reached, yielding the final plan $\Delta_t$.

Finally, we apply the lifecycle plan to the constraint state graph:
\begin{equation}
\mathcal{G}_t = \mathrm{Apply}(\mathcal{G}_{t-1}, b_t, \Delta_t).
\end{equation}
Given the LLM's lifecycle decisions, the $\mathrm{Apply}$ function
performs a deterministic state transition by updating the graph state
and the lifecycle attributes of the constraint nodes within the
active branch $b_t$.

\newcommand{\sd}[1]{\ensuremath{_{\scriptstyle(#1)}}}
\newcommand{\tbBest}[2]{\textbf{#1\sd{#2}}}
\newcommand{\tbSecond}[2]{\underline{#1\sd{#2}}}

\begin{table*}[t]
\centering
\small
\setlength{\tabcolsep}{2.6pt}
\begin{tabular}{llcccccccc}
\toprule
\textbf{Backbone} & \textbf{Method} & \textbf{EDR$_{len}$} & \textbf{EDR$_{acc}$} & \textbf{EDR$_{succ}$} & \textbf{EDR$_{lss}$} & \textbf{CSR(\%)} & \textbf{ISR(\%)} & \textbf{REC(\%)} & \textbf{ROB(\%)} \\
\midrule

\multirow{5}{*}{\raisebox{-4ex}{\shortstack[c]{Llama-3.1-8B\\-Instruct}}}
& LLM-only   & 6.17\sd{0.07} & 3.53\sd{0.04} & 2.38\sd{0.05} & 1.63\sd{0.03} & 57.17\sd{0.03} & 38.52\sd{0.40} & 12.68\sd{0.32} & 26.43\sd{0.29} \\
& MemoryBank & 6.25\sd{0.03} & 3.56\sd{0.01} & 2.43\sd{0.01} & 1.75\sd{0.02} & 56.95\sd{0.20} & 38.93\sd{0.05} & \tbSecond{13.54}{0.37} & 28.42\sd{0.06} \\
& A-MEM      & 5.55\sd{0.03} & 2.86\sd{0.01} & 1.85\sd{0.01} & 1.41\sd{0.04} & 51.59\sd{0.04} & 33.35\sd{0.26} & 12.15\sd{0.45} & 25.12\sd{0.17} \\
& GraphIF    & \tbSecond{6.40}{0.07} & \tbSecond{3.72}{0.02} & \tbSecond{2.54}{0.02} & \tbBest{1.87}{0.08} & \tbBest{58.04}{0.38} & \tbSecond{39.67}{0.73} & 13.34\sd{0.38} & \tbSecond{28.60}{0.29} \\
\cmidrule(lr){2-10}
& \textsc{CLIF} & \tbBest{6.55}{0.02} & \tbBest{3.79}{0.02} & \tbBest{2.61}{0.01} & \tbSecond{1.83}{0.01} & \tbSecond{57.86}{0.08} & \tbBest{39.92}{0.04} & \tbBest{15.06}{0.11} & \tbBest{30.45}{0.26} \\

\midrule
\multirow{5}{*}{\raisebox{-4ex}{\shortstack[c]{Qwen2.5-7B\\-Instruct}}}
& LLM-only   & 5.79\sd{0.03} & 3.06\sd{0.01} & 2.05\sd{0.01} & 1.56\sd{0.01} & 52.79\sd{0.02} & 35.44\sd{0.17} & 11.67\sd{0.08} & 26.19\sd{0.16} \\
& MemoryBank & 5.63\sd{0.02} & 2.91\sd{0.01} & 1.97\sd{0.01} & 1.45\sd{0.01} & 51.64\sd{0.08} & 34.91\sd{0.05} & 11.13\sd{0.24} & 25.17\sd{0.02} \\
& A-MEM      & 5.98\sd{0.02} & 3.27\sd{0.02} & 2.21\sd{0.02} & 1.61\sd{0.02} & 54.70\sd{0.50} & 36.92\sd{0.46} & 13.24\sd{0.35} & 27.52\sd{0.45} \\
& GraphIF & \tbSecond{6.39}{0.03} & \tbSecond{3.73}{0.04} & \tbSecond{2.54}{0.04} & \tbSecond{1.84}{0.07} & \tbSecond{58.40}{0.39} & \tbSecond{39.82}{0.84} & \tbSecond{13.58}{0.18} & \tbSecond{30.26}{0.42} \\
\cmidrule(lr){2-10}
& \textsc{CLIF} & \tbBest{7.42}{0.02} & \tbBest{4.53}{0.01} & \tbBest{3.18}{0.02} & \tbBest{2.12}{0.03} & \tbBest{61.01}{0.09} & \tbBest{42.87}{0.30} & \tbBest{20.08}{0.25} & \tbBest{35.13}{0.24} \\

\midrule
\multirow{5}{*}{\raisebox{-4ex}{\shortstack[c]{Qwen2.5-14B\\-Instruct}}}
& LLM-only   & 6.60\sd{0.01} & 3.89\sd{0.01} & 2.76\sd{0.03} & 1.97\sd{0.06} & 58.92\sd{0.16} & 41.80\sd{0.40} & 14.26\sd{0.19} & 32.70\sd{0.20} \\
& MemoryBank & 6.45\sd{0.02} & 3.88\sd{0.01} & 2.79\sd{0.01} & 2.03\sd{0.01} & 60.13\sd{0.02} & 43.33\sd{0.13} & 12.94\sd{0.17} & 32.14\sd{0.03} \\
& A-MEM      & 6.43\sd{0.02} & 3.82\sd{0.03} & 2.67\sd{0.01} & 2.01\sd{0.02} & 59.39\sd{0.19} & 41.52\sd{0.07} & 13.20\sd{0.11} & 31.60\sd{0.19} \\
& GraphIF    & \tbSecond{7.01}{0.07} & \tbSecond{4.35}{0.01} & \tbSecond{3.08}{0.00} & \tbSecond{2.19}{0.06} & \tbSecond{62.09}{0.50} & \tbSecond{43.91}{0.35} & \tbSecond{16.12}{0.36} & \tbSecond{34.79}{0.17} \\
\cmidrule(lr){2-10}
& \textsc{CLIF} & \tbBest{9.19}{0.05} & \tbBest{6.51}{0.05} & \tbBest{4.68}{0.04} & \tbBest{2.88}{0.01} & \tbBest{70.81}{0.09} & \tbBest{50.94}{0.12} & \tbBest{22.30}{0.19} & \tbBest{40.47}{0.12} \\

\midrule
\multirow{5}{*}{\raisebox{-1ex}{GPT-4o-mini}}
& LLM-only   & 6.23\sd{0.01} & 3.65\sd{0.02} & 2.48\sd{0.07} & 1.79\sd{0.13} & 58.58\sd{0.31} & 39.81\sd{1.03} & 13.12\sd{0.21} & 29.92\sd{0.72} \\
& MemoryBank & 5.97\sd{0.02} & 3.36\sd{0.01} & 2.24\sd{0.06} & 1.64\sd{0.13} & 56.25\sd{0.23} & 37.52\sd{0.80} & 12.32\sd{0.35} & 27.06\sd{0.72} \\
& A-MEM      & 6.77\sd{0.07} & 4.19\sd{0.17} & 2.88\sd{0.14} & 2.09\sd{0.20} & 61.90\sd{1.88} & 42.51\sd{1.67} & \tbSecond{14.52}{1.73} & 32.28\sd{0.01} \\
& GraphIF    & \tbSecond{6.86}{0.03} & \tbSecond{4.35}{0.02} & \tbSecond{3.02}{0.01} & \tbSecond{2.20}{0.02} & \tbSecond{63.39}{0.05} & \tbSecond{44.05}{0.35} & 14.44\sd{0.09} & \tbSecond{33.71}{0.40} \\
\cmidrule(lr){2-10}
& \textsc{CLIF} & \tbBest{8.46}{0.07} & \tbBest{5.82}{0.04} & \tbBest{4.16}{0.03} & \tbBest{2.81}{0.09} & \tbBest{68.84}{0.25} & \tbBest{49.25}{0.27} & \tbBest{20.15}{0.43} & \tbBest{39.86}{0.29} \\

\bottomrule
\end{tabular}
\caption{Performance of different methods with different backbone models on EvolIF. LLM-only directly conditions the backbone model on the full dialogue history. All results are reported as mean ($\pm$ std). The best and second-best results under each backbone are highlighted in bold and underlined, respectively.}
\label{tab:evolif_main_results}
\end{table*}

\begin{table}[!t]
\centering
\small
\setlength{\tabcolsep}{3.0pt}
\begin{tabular}{lccccc}
\toprule
\textbf{Method}
& \textbf{IM (\%)}
& \textbf{SC (\%)}
& \textbf{IR (\%)}
& \textbf{RVE (\%)}
& \textbf{Overall (\%)} \\
\midrule
LLM-only & 17.70 & 10.00 & 18.84 & 21.95 & 17.12 \\
GraphIF & \textbf{20.35} & 20.00 & 36.23 & 19.51 & 24.02 \\
\textsc{CLIF} & 18.58 & \textbf{22.00} & \textbf{37.68} & \textbf{26.83} & \textbf{26.27} \\
\bottomrule
\end{tabular}
\caption{Comparison between \textsc{CLIF} and baselines on MultiChallenge with Qwen2.5-14B-Instruct. IM, SC, IR, and RVE denote inference memory, self-coherence, instruction retention, and reliable version editing, respectively.}
\label{tab:multichallenge}
\end{table}

\subsection{Contract-guided Response Refinement}
This module turns the tracked constraint state into an executable specification
for response generation and bounded refinement. Given the
resolved topic branch \(b_t\), inline evidence \(E_t\), and the updated state
graph \(\mathcal{G}_t\), a contract \(K_t\) is compiled as:
\begin{equation}
K_t = \mathrm{Compile}(b_t, E_t; \mathcal{G}_t).
\end{equation}
The execution view in \(K_t\) lists active \textit{global} constraints,
\textit{topic}-scoped constraints in \(b_t\), and constraints specific
to the current \textit{turn}. It also includes obsolete rules, relevant
branch history, and the inline evidence \(E_t\).

We use the serialized contract together with the current utterance to generate a
response:
\begin{equation}
\hat{y}_t =
\mathrm{LLM}^{\mathrm{gen}}(u_t, \mathrm{Serialize}(K_t)).
\end{equation}
The serialized contract makes the current constraint state explicit. It lists valid
constraints as requirements to satisfy and marks revoked or superseded constraints
as inactive. This reduces the burden on the generation model to infer applicable
rules from long-range dialogue context.

Inspired by recent verify-and-refine frameworks for complex instruction
following, such as Divide-Verify-Refine and DeCRIM, we further refine the draft response through contract-guided auditing. The draft \(\hat{y}_t\) is
checked against the same contract:
\begin{equation}
Q_t =
\mathrm{Merge}
\left(
V^{\mathrm{mech}}(\hat{y}_t, K_t),
\mathrm{LLM}^{\mathrm{audit}}(\hat{y}_t, K_t)
\right).
\end{equation}
Here, \(V^{\mathrm{mech}}\) denotes \textsc{CLIF}'s internal deterministic validators for mechanical
constraints, such as format and length, while the LLM auditor handles semantic
constraints, such as tone and audience. The merged audit report \(Q_t\)
identifies violated constraints and provides preservation instructions for
constraints that are already satisfied.

When violations are found, targeted repair is performed:
\begin{equation}
\tilde{y}_t =
\mathrm{LLM}^{\mathrm{repair}}(\hat{y}_t, K_t, Q_t).
\end{equation}
We instruct the repair model to address only the failed constraints while
preserving the original task content and the requirements already satisfied.
To avoid over-repair, we accept the revised response only if it improves contract
satisfaction without introducing regressions.
The contract thus serves as a prompt for generation and as a stable reference for
auditing, diagnosis, and response refinement.

\section{Experiments}

\subsection{Experimental Setup}

\paragraph{Dataset and Evaluation.}

We primarily evaluate \textsc{CLIF} on EvolIF~\cite{evolif}, a recent benchmark
for multi-turn instruction following that adaptively extends each dialogue until repeated
failures exhaust a patience threshold. This evolving evaluation process
measures instruction-following performance, failure recovery, and long-horizon
interaction stability as requirements change across turns. We additionally
evaluate \textsc{CLIF} on MultiChallenge~\cite{2025multichallenge}, which
assesses models' ability to retain prior instructions, integrate earlier
information, maintain consistency, and revise previous outputs across
multi-turn interactions.

For EvolIF, we adopt its adaptive evaluation protocol and report Constraint
Satisfaction Rate (CSR) and Instruction Satisfaction Rate (ISR) at the
constraint and instruction levels, respectively~\cite{2025cfbench}. We also
report Endurance (EDR) metrics for sustained dialogue performance, Recovery
(REC) for post-failure recovery, and Robustness (ROB) for overall interaction
stability~\cite{evolif}. Objective constraints are evaluated using deterministic
checkers, while semantic or subjective constraints are assessed by GPT-4o as an LLM judge~\cite{2023judging}. On MultiChallenge, we follow its official evaluation protocol and report the category-level and overall scores.
Details of the evaluation and metric definitions are provided in Appendix~B.

\paragraph{Backbone Models and Baselines.}
We evaluate all methods using four backbone models, including three
open-source instruction-tuned models, Llama-3.1-8B-Instruct~\cite{2024llama3}, Qwen2.5-7B-Instruct, and
Qwen2.5-14B-Instruct~\cite{2025qwen25}, as well as the closed-source
GPT-4o-mini~\cite{2024gpt4omini}.

For comparison, we include LLM-only, which directly conditions the backbone
on the full dialogue history; GraphIF~\cite{2026graphif}, a directly related
method that organizes inter-turn relations; and two representative
memory-augmented methods, MemoryBank~\cite{2024memorybank} and
A-MEM~\cite{2025amem}. Detailed descriptions and implementation settings are provided in Appendix~B.

\begin{figure}[t]
    \centering
    \includegraphics[width=0.96\columnwidth]{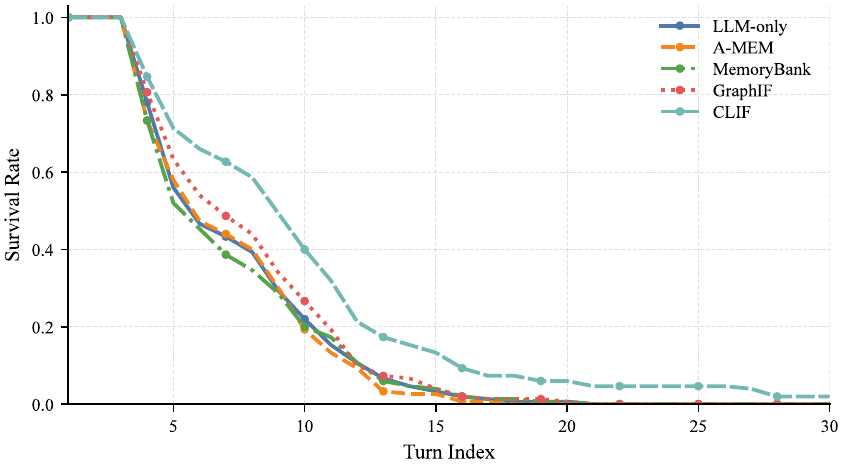}
    \caption{Dialogue survival curves across turns on EvolIF using
Qwen2.5-14B-Instruct.}
    \label{fig:survival_curve}
\end{figure}

\subsection{Main Results}

\paragraph{Comparison with Existing Methods.}
Experimental results in Table~\ref{tab:evolif_main_results} show that
\textsc{CLIF} achieves the strongest overall performance across the four
backbones. On Qwen2.5-14B-Instruct, it improves CSR, REC, and ROB over
GraphIF by 8.72, 6.18, and 5.68 percentage points, respectively.
Memory-based methods yield limited or inconsistent gains, suggesting that
retrieving or organizing past interactions does not necessarily produce a
clean representation of the current instruction state. Retrieved memories may remain semantically related even when they
no longer apply to the current response. GraphIF's gains across
several metrics indicate that modeling inter-turn relations is
beneficial. However, its
turn-level representation may be too coarse to capture fine-grained changes
to individual constraints. In contrast, \textsc{CLIF} explicitly tracks
constraint lifecycles, reducing interference from outdated requirements and
supporting more reliable instruction following as dialogue requirements
evolve.

\paragraph{Results on MultiChallenge.}
We further evaluate \textsc{CLIF} on MultiChallenge using
Qwen2.5-14B-Instruct. As shown in Table~\ref{tab:multichallenge},
\textsc{CLIF} achieves the highest overall score and performs best in
self-coherence, instruction retention, and reliable version editing.
GraphIF remains stronger in inference memory, which may reflect the
advantage of its inter-turn relation modeling in aggregating information
distributed across earlier turns. These results indicate that
explicit constraint lifecycle tracking supports a broader range of
multi-turn capabilities. This advantage may stem from \textsc{CLIF}'s ability to
preserve still-valid requirements while selectively updating constraints
revised in later turns.

\begin{table}[!t]
\centering
\small
\setlength{\tabcolsep}{3.2pt}
\begin{tabular}{lcccc}
\toprule
\textbf{Method}
& \textbf{EDR$_{succ}\uparrow$}
& \textbf{CSR$\uparrow$}
& \textbf{REC$\uparrow$}
& \textbf{ROB$\uparrow$} \\
\midrule
DeepSeek-V3.2 {\scriptsize(671B)}     & 4.62 & 73.15 & 15.87 & 44.42 \\
\textbf{Qwen2.5 + \textsc{CLIF} {\scriptsize(14B)}}                        & \textbf{4.68} & \textbf{70.81} & \textbf{22.30} & \textbf{40.47} \\
Seed-1.6 {\scriptsize(230B)}          & 4.20 & 70.44 & 15.90 & 39.43 \\
Llama-4-Maverick {\scriptsize(400B)}  & 3.90 & 64.37 & 19.05 & 39.37 \\
Mistral-Large-3 {\scriptsize(675B)}   & 3.91 & 68.34 & 15.79 & 38.56 \\
\bottomrule
\end{tabular}
\caption{Comparison between \textsc{CLIF} with Qwen2.5-14B-Instruct and larger standalone models on EvolIF.}
\label{tab:large_model_comparison}
\end{table}

\begin{figure}[!t]
    \centering
    \includegraphics[width=\columnwidth]{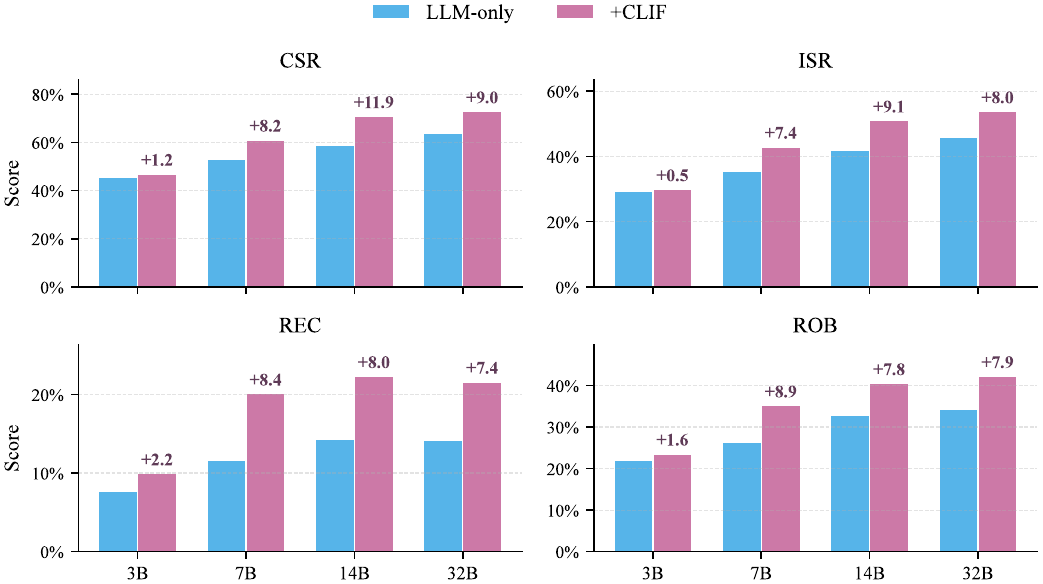}
    \caption{Performance of Qwen2.5-Instruct models of different parameter scales as backbone models on EvolIF.}
    \label{fig:qwen_scaling_bar}
\end{figure}

\paragraph{Comparison with Large-scale Reference Models.}
As shown in Table~\ref{tab:large_model_comparison}, \textsc{CLIF} with Qwen2.5-14B-Instruct remains competitive with several substantially larger models. It achieves generally stronger overall performance than Seed-1.6, Llama-4-Maverick, and Mistral-Large-3, while attaining the highest REC among the compared methods. This result suggests that explicit lifecycle management can compensate for part of the advantage otherwise provided by model scale when instructions are repeatedly revised or revoked. Appendix C further shows that \textsc{CLIF} yields substantial gains on the larger backbone, especially in endurance and recovery.

\paragraph{Backbone Scaling and Sensitivity.}
Figure~\ref{fig:qwen_scaling_bar} shows that \textsc{CLIF} consistently
improves performance across Qwen2.5-Instruct backbones of different parameter
scales. Gains are more modest with Qwen2.5-3B-Instruct and Llama-3.1-8B-Instruct. We hypothesize that
differences in backbone capabilities and sensitivity affect how reliably
models parse constraints and plan lifecycle updates. Detailed diagnostic
analyses are provided in Appendix~D.

\paragraph{Long-horizon Instruction Tracking.}
\textsc{CLIF} retains a larger proportion of active dialogue sessions,
especially in later turns. As illustrated in
Figure~\ref{fig:survival_curve}, all methods exhibit marked declines around
the fifth and tenth turns, reflecting common performance drops in
long-horizon dialogues. \textsc{CLIF} moderates these declines and maintains
a higher survival rate in later turns. This pattern indicates that explicit
constraint lifecycle tracking helps preserve valid requirements while
resolving outdated or conflicting ones, thereby reducing error accumulation
over long interactions. Additional results in Appendix D demonstrate \textsc{CLIF}'s stronger constraint satisfaction performance and higher turn-level success rates, while
Appendix E presents a case study illustrating how \textsc{CLIF} tracks
constraint updates across topic shifts.

\begin{table}[tb]
\centering
\small
\setlength{\tabcolsep}{5.5pt}
\begin{tabular}{lcccc}
\toprule
\textbf{Method}
& \textbf{CSR$\uparrow$}
& \textbf{ISR$\uparrow$}
& \textbf{REC$\uparrow$}
& \textbf{ROB$\uparrow$} \\
\midrule
\textsc{CLIF}
& \textbf{70.81}
& \textbf{50.94}
& \textbf{22.30}
& \textbf{40.47} \\
\hspace{0.3em}w/o CRR
& 69.01
& 48.91
& 19.65
& 38.15 \\
\hspace{0.3em}w/o TCT
& 65.66
& 46.66
& 17.34
& 37.09 \\
\hspace{0.3em}w/o TSP
& 65.07
& 45.62
& 15.28
& 35.72 \\
\midrule
\hspace{0.3em}w/o TCT\,\&\,CRR
& 65.58
& 46.59
& 17.30
& 36.97 \\
\hspace{0.3em}w/o TSP\,\&\,CRR
& 64.92
& 45.32
& 15.41
& 35.57 \\
\bottomrule
\end{tabular}
\caption{Ablation study of \textsc{CLIF} on EvolIF with Qwen2.5-14B-Instruct. TSP, TCT, and CRR denote the three core modules of \textsc{CLIF}.}
\label{tab:ablation}
\end{table}

\begin{table}[t]
\centering
\small
\setlength{\tabcolsep}{2.2pt}
\begin{tabular}{lccccc}
\toprule
\textbf{Method}
& \textbf{EDR$_{len}\uparrow$}
& \textbf{ROB$\uparrow$}
& \textbf{Turns$\uparrow$}
& \textbf{Calls/T$\downarrow$}
& \textbf{Sec/T$\downarrow$} \\
\midrule
LLM-only      & 6.60 & 32.70 & 990  & \textbf{1.00} & \textbf{7.22} \\
GraphIF       & 7.01 & 34.79 & 1052 & 7.92 & 38.63 \\
\textsc{CLIF} w/o CRR  & 8.57 & 38.15 & 1286 & 3.97 & 13.89 \\
\textsc{CLIF}          & \textbf{9.19} & \textbf{40.47} & \textbf{1379} & 6.16 & 25.86 \\
\bottomrule
\end{tabular}
\caption{Cost-efficiency comparison on Qwen2.5-14B-Instruct.}
\label{tab:cost_efficiency}
\end{table}

\begin{figure}[t]
    \centering
    \includegraphics[width=0.96\columnwidth]{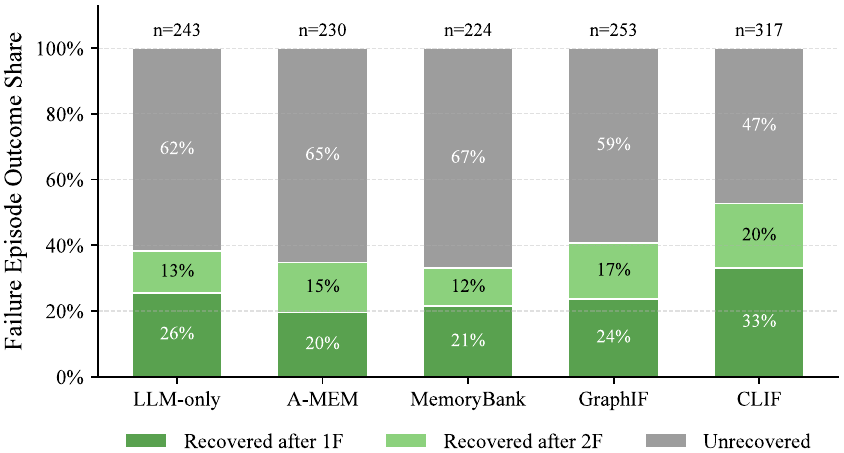}
    \caption{Failure recovery outcomes across methods on Qwen2.5-14B-Instruct.}
    \label{fig:failure_recovery}
\end{figure}

\subsection{Ablation Study}
We conduct ablation studies on Qwen2.5-14B-Instruct to examine each
component of \textsc{CLIF}. Without CRR, we use the initial response
as the final output. In the TCT ablation, we replace constraint
lifecycle tracking with a single-pass constraint organization step
that summarizes the available requirements. To ablate TSP, we extract
raw signals in one pass and omit canonical profiling of the identified
constraints. We also evaluate the upstream modules independently of downstream refinement. Table~\ref{tab:ablation} reports the results.

All four metrics decline when CRR is removed from \textsc{CLIF}. This shows that verification and targeted repair can correct constraint violations that remain
in the initial response. Replacing TCT with a single-pass constraint
organization step leads to a substantially larger drop in performance.
Without explicit lifecycle tracking, the model must infer whether
the status of each earlier constraint has changed. Such inferences
become unreliable when user instructions evolve across turns or multiple
topics are interleaved. The largest drop occurs when we remove TSP.
Tracking raw constraints directly without canonical profiling makes
it difficult to align semantically equivalent or partially revised
requirements across turns. Poor alignment, in turn, undermines
subsequent state updates and makes it harder to construct a coherent
contract. Moreover, isolating TSP and TCT from downstream refinement shows that retaining CRR yields only limited gains when either upstream module is removed. This indicates that explicit parsing and lifecycle tracking are key drivers of \textsc{CLIF}, and that response refinement is more effective when grounded in an accurate contract.

\subsection{Failure Recovery Analysis}
We evaluate the ability of different methods to restore instruction following across all observed failure episodes. As shown in Figure~\ref{fig:failure_recovery}, \textsc{CLIF} recovers in 53\% of failure episodes after at most two consecutive failed turns, including 33\% that recover after only one failed turn. This advantage suggests that constraint lifecycle tracking helps \textsc{CLIF} maintain an executable view of the current instruction state as requirements are revised or revoked. By resolving outdated or conflicting requirements, \textsc{CLIF} enables more effective recovery after failures in long multi-turn interactions.

\subsection{Cost-efficiency Analysis}
As shown in Table~\ref{tab:cost_efficiency}, \textsc{CLIF} outperforms the directly related method GraphIF with fewer model calls and lower per-turn latency. Nevertheless, compared with single-pass LLM-only generation, full \textsc{CLIF} still incurs higher latency and call overhead. With CRR disabled, \textsc{CLIF} incurs less overhead and still outperforms the baselines. This practical lower-latency alternative
illustrates the trade-off between efficiency and refinement-driven
reliability.

\section{Conclusion}
In this paper, we formulate multi-turn instruction following as a constraint lifecycle tracking problem and introduce \textsc{CLIF}, a training-free and backbone-agnostic framework. \textsc{CLIF} parses turn-level constraint signals, maintains their lifecycle states across topic branches, and compiles currently valid requirements into a contract to guide response generation and repair detected violations. Extensive experiments on EvolIF across four backbones demonstrate that \textsc{CLIF} achieves the strongest overall performance, with notable gains in long-horizon stability and failure recovery, while incurring lower inference costs than the primary baseline. Overall, our work shows that explicitly maintaining the evolving state of user requirements provides an effective and general approach to reliable multi-turn instruction following.

\section*{Acknowledgments}
This work was supported by the National Natural Science Foundation of China (Grant Nos. 62602463 and 62672454) and the Tianjin University Special Program for Strategy-Led Interdisciplinary Research.

\bibliography{aaai2027}

@article{intro_Dialoguesurvey,
  title={A survey on recent advances in {LLM}-based multi-turn dialogue systems},
  author={Yi, Zihao and Ouyang, Jiarui and Xu, Zhe and Liu, Yuwen and Liao, Tianhao and Luo, Haohao and Shen, Ying},
  journal={ACM Computing Surveys},
  volume={58},
  number={6},
  pages={1--38},
  year={2026},
  publisher={ACM New York, NY}
}

@inproceedings{liu2026agentskg,
  title={AgentsKG: A Hierarchical Multi-Agent Framework for Open-Domain Knowledge Graph Construction},
  author={Liu, Shilong and Liu, Yongqiang and Liu, Jiye and Guo, Xuan and Li, Tianpeng and Peng, Qiyao and Wang, Wenjun},
  booktitle={Proceedings of the 32nd ACM SIGKDD Conference on Knowledge Discovery and Data Mining V. 2},
  pages={3294--3305},
  year={2026}
}

@inproceedings{liu2026beyond,
  title={Beyond Passive Debate: Intent-Driven Multi-Agent Deliberation for Reasoning under Incomplete Knowledge Graphs},
  author={Liu, Yongqiang and Peng, Qiyao and Liu, Binrong and Chen, Jiawei and Li, XueWei and Yuan, Ning},
  booktitle={Proceedings of the 2026 Conference on Empirical Methods in Natural Language Processing},
  pages={19695--19712},
  year={2026}
}

@inproceedings{intro_WildChat,
title={WildChat: 1M Chat{GPT} Interaction Logs in the Wild},
author={Wenting Zhao and Xiang Ren and Jack Hessel and Claire Cardie and Yejin Choi and Yuntian Deng},
booktitle={The Twelfth International Conference on Learning Representations},
year={2024},
url={https://openreview.net/forum?id=Bl8u7ZRlbM}
}

@misc{intro_survy1,
      title={Beyond Single-Turn: A Survey on Multi-Turn Interactions with Large Language Models}, 
      author={Yubo Li and Xiaobin Shen and Yidi Miao and Xinyu Yao and Xueying Ding and Ramayya Krishnan and Rema Padman},
      year={2025},
      eprint={2504.04717},
      archivePrefix={arXiv},
      primaryClass={cs.CL},
      url={https://arxiv.org/abs/2504.04717}, 
}

@inproceedings{llmGetLost,
title={{LLM}s Get Lost In Multi-Turn Conversation},
author={Philippe Laban and Hiroaki Hayashi and Yingbo Zhou and Jennifer Neville},
booktitle={The Fourteenth International Conference on Learning Representations},
year={2026},
url={https://openreview.net/forum?id=VKGTGGcwl6}
}

@inproceedings{mt-eval,
  title={{MT-Eval}: A multi-turn capabilities evaluation benchmark for large language models},
  author={Kwan, Wai-Chung and Zeng, Xingshan and Jiang, Yuxin and Wang, Yufei and Li, Liangyou and Shang, Lifeng and Jiang, Xin and Liu, Qun and Wong, Kam-Fai},
  booktitle={Proceedings of the 2024 Conference on Empirical Methods in Natural Language Processing},
  pages={20153--20177},
  year={2024}
}

@inproceedings{structflowbench,
  title={{StructFlowBench}: A structured flow benchmark for multi-turn instruction following},
  author={Li, Jinnan and Li, Jinzhe and Wang, Yue and Chang, Yi and Wu, Yuan},
  booktitle={Findings of the Association for Computational Linguistics: ACL 2025},
  pages={9322--9341},
  year={2025}
}

@inproceedings{2025multichallenge,
  title={{MultiChallenge}: A realistic multi-turn conversation evaluation benchmark challenging to frontier {LLMs}},
  author={Deshpande, Kaustubh and Sirdeshmukh, Ved and Mols, Johannes Baptist and Jin, Lifeng and Hernandez-Cardona, Ed-Yeremai and Lee, Dean and Kritz, Jeremy and Primack, Willow E and Yue, Summer and Xing, Chen},
  booktitle={Findings of the Association for Computational Linguistics: ACL 2025},
  pages={18632--18702},
  year={2025}
}

@inproceedings{evolif,
  title={One Battle After Another: Probing {LLM}s' Limits on Multi-Turn Instruction Following with a Benchmark Evolving Framework},
  author={Jia, Qi and Shen, Ye and Song, Xiujie and Zhang, Kaiwei and Wang, Shibo and Pei, Dun and Zhu, Xiangyang and Zhai, Guangtao},
  booktitle={Proceedings of the 64th Annual Meeting of the Association for Computational Linguistics (Volume 1: Long Papers)},
  pages={9574--9590},
  year={2026}
}

@misc{2024multiif,
      title={{Multi-IF}: Benchmarking {LLMs} on Multi-Turn and Multilingual Instructions Following}, 
      author={Yun He and Di Jin and Chaoqi Wang and Chloe Bi and Karishma Mandyam and Hejia Zhang and Chen Zhu and Ning Li and Tengyu Xu and Hongjiang Lv and Shruti Bhosale and Chenguang Zhu and Karthik Abinav Sankararaman and Eryk Helenowski and Melanie Kambadur and Aditya Tayade and Hao Ma and Han Fang and Sinong Wang},
      year={2024},
      eprint={2410.15553},
      archivePrefix={arXiv},
      primaryClass={cs.CL},
      url={https://arxiv.org/abs/2410.15553}, 
}

@inproceedings{2024mt101,
  title={{MT-Bench-101}: A fine-grained benchmark for evaluating large language models in multi-turn dialogues},
  author={Bai, Ge and Liu, Jie and Bu, Xingyuan and He, Yancheng and Liu, Jiaheng and Zhou, Zhanhui and Lin, Zhuoran and Su, Wenbo and Ge, Tiezheng and Zheng, Bo and others},
  booktitle={Proceedings of the 62nd Annual Meeting of the Association for Computational Linguistics (Volume 1: Long Papers)},
  pages={7421--7454},
  year={2024}
}

@inproceedings{2025cfbench,
  title={{CFBench}: A comprehensive constraints-following benchmark for {LLMs}},
  author={Zhang, Tao and Zhu, Chenglin and Shen, Yanjun and Luo, Wenjing and Zhang, Yan and Liang, Hao and Yang, Fan and Lin, Mingan and Qiao, Yujing and Chen, Weipeng and others},
  booktitle={Proceedings of the 63rd Annual Meeting of the Association for Computational Linguistics (Volume 1: Long Papers)},
  pages={32926--32944},
  year={2025}
}

@article{2023judging,
  title={Judging {LLM}-as-a-judge with {MT-Bench} and chatbot arena},
  author={Zheng, Lianmin and Chiang, Wei-Lin and Sheng, Ying and Zhuang, Siyuan and Wu, Zhanghao and Zhuang, Yonghao and Lin, Zi and Li, Zhuohan and Li, Dacheng and Xing, Eric and others},
  journal={Advances in Neural Information Processing Systems},
  volume={36},
  pages={46595--46623},
  year={2023}
}

@inproceedings{2026graphif,
  title={{GraphIF}: Enhancing Multi-Turn Instruction Following for Large Language Models with Relation Graph Prompt},
  author={Li, Zhenhe and Lin, Can and Zheng, Ling and Wei, Wen-Da and Liang, Junli and Song, Qi},
  booktitle={Proceedings of the AAAI Conference on Artificial Intelligence},
  volume={40},
  pages={31879--31887},
  year={2026}
}

@inproceedings{2024parrot,
  title={Parrot: Enhancing multi-turn instruction following for large language models},
  author={Sun, Yuchong and Liu, Che and Zhou, Kun and Huang, Jinwen and Song, Ruihua and Zhao, Wayne Xin and Zhang, Fuzheng and Zhang, Di and Gai, Kun},
  booktitle={Proceedings of the 62nd Annual Meeting of the Association for Computational Linguistics (Volume 1: Long Papers)},
  pages={9729--9750},
  year={2024},
  publisher = {Association for Computational Linguistics}
}

@inproceedings{2023UltraChat,
  title={Enhancing chat language models by scaling high-quality instructional conversations},
  author={Ding, Ning and Chen, Yulin and Xu, Bokai and Qin, Yujia and Hu, Shengding and Liu, Zhiyuan and Sun, Maosong and Zhou, Bowen},
  booktitle={Proceedings of the 2023 Conference on Empirical Methods in Natural Language Processing},
  pages={3029--3051},
  year={2023}
}

@inproceedings{dong2025self,
  title={Self-play with execution feedback: Improving instruction-following capabilities of large language models},
  author={Dong, Guanting and Lu, Keming and Li, Chengpeng and Xia, Tingyu and Yu, Bowen and Zhou, Chang and Zhou, Jingren},
  booktitle={The Thirteenth International Conference on Learning Representations},
  year={2025}
}

@inproceedings{2024memorybank,
  title={{MemoryBank}: Enhancing large language models with long-term memory},
  author={Zhong, Wanjun and Guo, Lianghong and Gao, Qiqi and Ye, He and Wang, Yanlin},
  booktitle={Proceedings of the AAAI Conference on Artificial Intelligence},
  volume={38},
  pages={19724--19731},
  year={2024}
}

@inproceedings{2025amem,
title={A-Mem: Agentic Memory for {LLM} Agents},
author={Wujiang Xu and Zujie Liang and Kai Mei and Hang Gao and Juntao Tan and Yongfeng Zhang},
booktitle={The Thirty-ninth Annual Conference on Neural Information Processing Systems},
pages={17577--17604},
year={2025},
url={https://openreview.net/forum?id=FiM0M8gcct}
}

@inproceedings{2026gam,
  title={{GAM}: Hierarchical Graph-based Agentic Memory for {LLM} Agents},
  author={Wu, Zhaofen and Zhang, Hanrong and Lin, Fulin and Xu, Wujiang and Xu, Xinran and Chen, Yankai and Zou, Henry Peng and Chen, Shaowen and Zhang, Weizhi and Liu, Xue and Yu, Philip S. and Wang, Hongwei},
  booktitle={Proceedings of the 64th Annual Meeting of the Association for Computational Linguistics (Volume 1: Long Papers)},
  pages={34647--34664},
  year={2026}
}

@inproceedings{ong2025towards,
  title={Towards lifelong dialogue agents via timeline-based memory management},
  author={Ong, Kai Tzu-iunn and Kim, Namyoung and Gwak, Minju and Chae, Hyungjoo and Kwon, Taeyoon and Jo, Yohan and Hwang, Seung-won and Lee, Dongha and Yeo, Jinyoung},
  booktitle={Proceedings of the 2025 Conference of the Nations of the Americas Chapter of the Association for Computational Linguistics: Human Language Technologies (Volume 1: Long Papers)},
  pages={8631--8661},
  year={2025}
}

@inproceedings{jiang2024followbench,
  title={{FollowBench}: A multi-level fine-grained constraints following benchmark for large language models},
  author={Jiang, Yuxin and Wang, Yufei and Zeng, Xingshan and Zhong, Wanjun and Li, Liangyou and Mi, Fei and Shang, Lifeng and Jiang, Xin and Liu, Qun and Wang, Wei},
  booktitle={Proceedings of the 62nd Annual Meeting of the Association for Computational Linguistics (Volume 1: Long Papers)},
  pages={4667--4688},
  year={2024}
}

@article{madaan2023self,
  title={{Self-Refine}: Iterative refinement with self-feedback},
  author={Madaan, Aman and Tandon, Niket and Gupta, Prakhar and Hallinan, Skyler and Gao, Luyu and Wiegreffe, Sarah and Alon, Uri and Dziri, Nouha and Prabhumoye, Shrimai and Yang, Yiming and others},
  journal={Advances in Neural Information Processing Systems},
  volume={36},
  pages={46534--46594},
  year={2023}
}

@article{gutierrez2024hipporag,
  title={{HippoRAG}: Neurobiologically inspired long-term memory for large language models},
  author={Guti{\'e}rrez, Bernal J and Shu, Yiheng and Gu, Yu and Yasunaga, Michihiro and Su, Yu},
  journal={Advances in Neural Information Processing Systems},
  volume={37},
  pages={59532--59569},
  year={2024}
}

@inproceedings{zhu2025knowledge,
  title={Knowledge graph-guided retrieval augmented generation},
  author={Zhu, Xiangrong and Xie, Yuexiang and Liu, Yi and Li, Yaliang and Hu, Wei},
  booktitle={Proceedings of the 2025 Conference of the Nations of the Americas Chapter of the Association for Computational Linguistics: Human Language Technologies (Volume 1: Long Papers)},
  pages={8912--8924},
  year={2025}
}

@inproceedings{luo2024reasoning,
  title={Reasoning on graphs: Faithful and interpretable large language model reasoning},
  author={Luo, Linhao and Li, Yuan-Fang and Haffari, Reza and Pan, Shirui},
  booktitle={International Conference on Learning Representations},
  year={2024}
}

@inproceedings{2025-DVR,
    title = "Divide-Verify-Refine: Can {LLM}s Self-align with Complex Instructions?",
    author = "Zhang, Xianren and Tang, Xianfeng  and Liu, Hui and  Wu, Zongyu and He, Qi and Lee, Dongwon and Wang, Suhang",
    booktitle = "Findings of the Association for Computational Linguistics: ACL 2025",
    month = jul,
    year = "2025",
    url = "https://aclanthology.org/2025.findings-acl.709/",
    doi = "10.18653/v1/2025.findings-acl.709",
    pages = "13783--13800",
}

@inproceedings{2024-DeCRIM,
    title = "{LLM} Self-Correction with {D}e{CRIM}: Decompose, Critique, and Refine for Enhanced Following of Instructions with Multiple Constraints",
    author = "Ferraz, Thomas Palmeira  and Mehta, Kartik and Lin, Yu-Hsiang and Chang, Haw-Shiuan and  Oraby, Shereen and Liu, Sijia and Subramanian, Vivek and Chung, Tagyoung and Bansal, Mohit and Peng, Nanyun",
    booktitle = "Findings of the Association for Computational Linguistics: EMNLP 2024",
    month = nov,
    year = "2024",
    url = "https://aclanthology.org/2024.findings-emnlp.458/",
    doi = "10.18653/v1/2024.findings-emnlp.458",
    pages = "7773--7812",
}

@misc{2026stateupdate,
      title={A State-Update Prompting Strategy for Efficient and Robust Multi-turn Dialogue}, 
      author={Ziyi Liu},
      year={2025},
      eprint={2509.17766},
      archivePrefix={arXiv},
      primaryClass={cs.CL},
      url={https://arxiv.org/abs/2509.17766}, 
}

@misc{2025graphrag,
      title={From Local to Global: A {Graph RAG} Approach to Query-Focused Summarization}, 
      author={Darren Edge and Ha Trinh and Newman Cheng and Joshua Bradley and Alex Chao and Apurva Mody and Steven Truitt and Dasha Metropolitansky and Robert Osazuwa Ness and Jonathan Larson},
      year={2024},
      eprint={2404.16130},
      archivePrefix={arXiv},
      primaryClass={cs.CL},
      url={https://arxiv.org/abs/2404.16130}, 
}

@inproceedings{2025lightrag,
    title = "{L}ight{RAG}: Simple and Fast Retrieval-Augmented Generation",
    author = "Guo, Zirui and Xia, Lianghao and Yu, Yanhua and Ao, Tu and Huang, Chao",
    booktitle = "Findings of the Association for Computational Linguistics: EMNLP 2025",
    month = nov,
    year = "2025",
    url = "https://aclanthology.org/2025.findings-emnlp.568/",
    doi = "10.18653/v1/2025.findings-emnlp.568",
    pages = "10746--10761",
}

@inproceedings{2024KGP,
  title={Knowledge graph prompting for multi-document question answering},
  author={Wang, Yu and Lipka, Nedim and Rossi, Ryan A and Siu, Alexa and Zhang, Ruiyi and Derr, Tyler},
  booktitle={Proceedings of the AAAI Conference on Artificial Intelligence},
  volume={38},
  pages={19206--19214},
  year={2024}
}

@inproceedings{2024ToG,
title={Think-on-Graph: Deep and Responsible Reasoning of Large Language Model on Knowledge Graph},
author={Jiashuo Sun and Chengjin Xu and Lumingyuan Tang and Saizhuo Wang and Chen Lin and Yeyun Gong and Lionel Ni and Heung-Yeung Shum and Jian Guo},
booktitle={The Twelfth International Conference on Learning Representations},
year={2024},
url={https://openreview.net/forum?id=nnVO1PvbTv}
}

@inproceedings{2024graphreader,
  title={{GraphReader}: Building graph-based agent to enhance long-context abilities of large language models},
  author={Li, Shilong and He, Yancheng and Guo, Hangyu and Bu, Xingyuan and Bai, Ge and Liu, Jie and Liu, Jiaheng and Qu, Xingwei and Li, Yangguang and Ouyang, Wanli and others},
  booktitle={Findings of the Association for Computational Linguistics: EMNLP 2024},
  pages={12758--12786},
  year={2024}
}

@misc{2024gpt4omini,
  author = {{OpenAI}},
  title = {{GPT-4o mini: advancing cost-efficient intelligence}},
  year = {2024},
  month = jul,
  howpublished = {OpenAI},
  note = {Available at: \url{https://openai.com/index/gpt-4o-mini-advancing-cost-efficient-intelligence/}}
}

@misc{2025qwen25,
      title={Qwen2.5 Technical Report}, 
      author={An Yang and others},
      year={2024},
      eprint={2412.15115},
      archivePrefix={arXiv},
      primaryClass={cs.CL},
      url={https://arxiv.org/abs/2412.15115}, 
}

@misc{2024llama3,
      title={The Llama 3 Herd of Models}, 
      author={Aaron Grattafiori and others},
      year={2024},
      eprint={2407.21783},
      archivePrefix={arXiv},
      primaryClass={cs.AI},
      url={https://arxiv.org/abs/2407.21783}, 
}

\appendix
\clearpage

\section*{Appendix}

\subsection{Overview}
\label{app:overview}
This appendix provides supplementary details for CLIF. We first describe the
constraint taxonomy and lifecycle states used to represent user requirements in
the constraint state graph. We then introduce evaluation details used in the
experiments, including metric computation and an additional evaluation benchmark.
Next, we report additional experimental results and further diagnostic analyses
that complement the main paper. Finally, we include qualitative case studies and
the prompt templates used by the main CLIF modules.

\subsection{A\quad Constraint Taxonomy and Lifecycle States}
\label{app:constraint_taxonomy}

\paragraph{Constraint Taxonomy.} CLIF represents each user-specified requirement with a compact constraint profile. The profile separates the high-level role of a constraint from its surface wording, so that constraints expressed in different forms can still be
compared, updated, and verified within the same topic branch. In particular,
we use an abstract constraint type as a high-level semantic category, together
with a more fine-grained specific type, a normalized textual form, a constraint
nature, and a scope. This design allows the tracker to reason over lifecycle
relations such as repetition, replacement, and removal without relying only on
lexical overlap.

The abstract constraint types used in CLIF are defined as follows:

\begin{itemize}
    \item \textbf{Output control} captures constraints that regulate how the answer is externally realized rather than what it says. These constraints govern the response form, surface boundaries, and other directly observable output properties. Typical examples include requiring valid CSV, a fixed number of bullet points, or a specified ending phrase.

    \item \textbf{Content control} captures constraints that regulate the semantic substance of the answer. These constraints determine what information should be included, excluded, emphasized, or grounded in the response. Typical examples include answering only from a provided paragraph, avoiding a given topic, or focusing on a particular entity.

    \item \textbf{Style control} captures constraints that regulate the expressive manner of the answer. These constraints affect how the same content is presented to a reader, including its communicative tone, audience orientation, or viewpoint. Typical examples include using a formal tone, writing for children, or adopting a critic's perspective.

    \item \textbf{Process control} specifies constraints on the assistant's
    solving or interaction procedure rather than the final surface form alone.
    It covers reasoning visibility, step ordering, tool-use preferences,
    calculation methods, and interaction policies. Examples include solving the
    problem step by step, hiding intermediate reasoning, or asking a clarification question before answering.

    \item \textbf{Context control} specifies relations to previous turns,
    current topic context, provided evidence, or prior outputs. It is used when
    the constraint depends on conversational context. Examples include keeping
    the same format as the previous answer, revising only a prior section, or
    maintaining consistency with earlier terminology.

    \item \textbf{Unknown} is reserved for cases that are not valid constraints
    or cannot be reliably categorized. For example, a core task description such
    as ``write a quiz about bits'' is not treated as a constraint unless it
    imposes an additional controllable requirement.
\end{itemize}

For executable tracking, each abstract type is further refined by a
\textit{specific type}. For instance, output-control constraints may be
associated with \textit{format}, \textit{item\_count}, \textit{length},
\textit{punctuation}, or \textit{lexical\_include}; style-control constraints
may use \textit{tone}, \textit{audience}, or \textit{viewpoint}; and
content-control constraints may use \textit{grounding},
\textit{semantic\_include}, or \textit{semantic\_exclude}. CLIF also records
whether a constraint is mainly \textit{mechanical}, such as exact counts or
parseable formats, or \textit{semantic}, such as style, grounding, and discourse
requirements.

\paragraph{Constraint Lifecycle States.}
Beyond classification, CLIF maintains the temporal state of each constraint in
the constraint state graph. Each constraint node is associated with a source
turn, a valid interval, and a lifecycle status. This representation makes it
possible to preserve the history of user requirements while exposing only the
currently active constraints to response generation.

The lifecycle states are defined as follows:

\begin{itemize}
    \item \textbf{Active} indicates that the constraint is currently valid and
    should be enforced for the corresponding topic branch. Newly added
    constraints enter the graph with the active status.

    \item \textbf{Superseded} indicates that the constraint has been replaced by
    a later constraint controlling the same aspect. For example, if an earlier
    turn requires exactly four bullet points and a later turn changes the
    requirement to exactly nine bullet points, the earlier constraint is marked
    as superseded and the new one becomes active.

    \item \textbf{Revoked} indicates that the user has explicitly removed a
    previously active constraint. For example, if the user says that the answer
    no longer needs to avoid commas, the corresponding punctuation constraint is
    marked as revoked.

\end{itemize}

The lifecycle manager predicts structured operations over the profiled
constraints. An \textsc{Add} operation creates a new active node;
\textsc{Replace} closes the valid interval of the target node, marks it as
superseded, and activates the new constraint; \textsc{Remove} marks the target
node as revoked; and \textsc{Keep} leaves the matched active constraint
unchanged when the current turn merely reaffirms an existing requirement. These
operations are then applied deterministically to update the constraint state
graph for the current topic branch.

\begin{table*}[t]
\centering
\small
\setlength{\tabcolsep}{3.0pt}
\renewcommand{\arraystretch}{1.05}
\begin{tabular}{llcccccccc}
\toprule
\textbf{Backbone} & \textbf{Method}
& \textbf{EDR$_{len}$}
& \textbf{EDR$_{acc}$}
& \textbf{EDR$_{succ}$}
& \textbf{EDR$_{lss}$}
& \textbf{CSR(\%)}
& \textbf{ISR(\%)}
& \textbf{REC(\%)}
& \textbf{ROB(\%)} \\
\midrule

\multirow{5}{*}{\shortstack[c]{Gemma-2-9B\\-Instruct}}
& LLM-only   & 6.79 & 4.05 & \underline{2.83} & \underline{2.01} & 59.66 & \underline{41.71} & 15.64 & 31.06 \\
& MemoryBank & 6.54 & 3.86 & 2.68 & 1.93 & 59.03 & 40.98 & 13.49 & 31.05 \\
& A-MEM      & 6.26 & 3.51 & 2.42 & 1.81 & 56.09 & 38.66 & 13.18 & 30.58 \\
& GraphIF    & \underline{6.82} & \underline{4.07} & 2.79 & 1.97 & \underline{59.71} & 40.86 & \underline{15.80} & \underline{32.74} \\
\cmidrule(lr){2-10}
& \textsc{CLIF} & \textbf{7.73} & \textbf{5.05} & \textbf{3.55} & \textbf{2.43} & \textbf{65.29} & \textbf{45.86} & \textbf{18.38} & \textbf{36.60} \\
\bottomrule
\end{tabular}
\caption{Performance on EvolIF using Gemma-2-9B-Instruct as the backbone.}
\label{tab:appendix_gemma_results}
\end{table*}

\subsection{B\quad Experimental Details}
\label{app:evaluation_details}

\paragraph{Baseline Methods.}
We compare \textsc{CLIF} with representative inference-time methods covering
direct dialogue conditioning, memory augmentation, and graph-based dialogue
organization. All methods use the same backbone models and are evaluated under
the same dialogue construction, termination, and evaluation protocols.

\begin{itemize}
    \item \textbf{LLM-only} directly conditions the backbone model on the
    complete dialogue history without additional memory, graph construction,
    or explicit state management.

    \item \textbf{MemoryBank} stores information from previous interactions
    and retrieves relevant memories to support response generation in
    subsequent turns.

    \item \textbf{A-MEM} dynamically organizes historical memories and builds
    semantic associations among related information for later retrieval.

    \item \textbf{GraphIF} represents dependencies among dialogue turns as a
    directed relation graph and provides the organized dialogue structure to
    the backbone model during generation.
\end{itemize}

\paragraph{Implementation Details.}
We evaluate all methods using Llama-3.1-8B-Instruct,
Qwen2.5-7B-Instruct, Qwen2.5-14B-Instruct, and GPT-4o-mini, without
additional training or parameter updates. For all backbone models, we set
the decoding temperature to $0.7$, top-$p$ to $0.8$, and top-$k$ to $20$.
Each method is evaluated over three independent runs on 150 dialogues, and
the results are reported as mean and standard deviation. Each dialogue can
extend to at most 50 turns and terminates when repeated failures exhaust the
patience threshold of $P=3$.

For \textsc{CLIF}, Turn-level Semantic Parsing, Topic-aware Constraint
State Tracking, response generation, and response refinement all use the
same backbone model. The maximum number of iterations is set to
three. Experiments with open-source backbones are conducted locally on two
NVIDIA A800 80GB GPUs, whereas GPT-4o-mini is accessed through its API.

\paragraph{MultiChallenge Evaluation.}
For MultiChallenge, we follow the official evaluation
protocol and report self-coherence (SC), inference memory (IM), instruction
retention (IR), reliable version editing (RVE), and the overall score. We
evaluate LLM-only, GraphIF, and \textsc{CLIF} using Qwen2.5-14B-Instruct
under the same decoding configuration.

\begin{table*}[t]
\centering

\begin{minipage}{0.94\textwidth}
\centering
\small
\setlength{\tabcolsep}{3.5pt}
\renewcommand{\arraystretch}{1.0}

\begin{tabular}{lcccccccc}
\toprule
\textbf{Model}
& \textbf{EDR$_{\mathrm{len}}$}
& \textbf{EDR$_{\mathrm{acc}}$}
& \textbf{EDR$_{\mathrm{succ}}$}
& \textbf{EDR$_{\mathrm{lss}}$}
& \textbf{CSR (\%)}
& \textbf{ISR (\%)}
& \textbf{REC (\%)}
& \textbf{ROB (\%)} \\
\midrule

Gemini-3-Pro
& 16.36 & 14.11 & 11.41 & 7.17
& 86.22 & 69.72 & 27.50 & 60.81 \\

\textbf{DeepSeek-V3.2(+CLIF)}
& \textbf{12.29} & \textbf{9.84} & \textbf{7.49} & \textbf{4.53} & \textbf{80.01} & \textbf{60.90} & \textbf{27.66} & \textbf{50.76} \\

MiniMax-M2
& 11.75 & 9.19 & 7.17 & 4.77 & 78.22 & 60.98 & 24.29 & 54.54 \\
Kimi-K2
& 10.16 & 7.82 & 5.99 & 4.13 & 76.92 & 58.99 & 19.52 & 48.43 \\
Qwen3-235B
& 10.02 & 7.66 & 5.80 & 3.97 & 76.43 & 57.88 & 21.15 & 47.47 \\
Grok-4-Fast
& 9.52 & 7.29 & 5.50 & 4.13 & 76.58 & 57.77 & 16.01 & 46.03 \\
DeepSeek-V3.2
& 8.64 & 6.32 & 4.62 & 3.38 & 73.15 & 53.47 & 15.87 & 44.42 \\
Llama-4-Maverick
& 8.10 & 5.21 & 3.90 & 2.76 & 64.37 & 48.15 & 19.05 & 39.37 \\

\bottomrule
\end{tabular}

\caption{Comparison between CLIF-enhanced DeepSeek-V3.2 and strong standalone models on EvolIF.}
\label{tab:deepseek_v32_results}

\end{minipage}
\end{table*}

\paragraph{Evaluation Metrics.}
For EvolIF, we evaluate multi-turn instruction following from both outcome-oriented and
process-oriented perspectives. The outcome-oriented metrics measure whether the
model satisfies the constraints in each individual turn, while the
process-oriented metrics characterize how long the model can sustain a
conversation, how many successful turns it accumulates, whether it can recover
after failures, and how stable its instruction following remains across the
dialogue.

Let $\mathcal{D}$ denote the set of evaluated dialogues and $D=|\mathcal{D}|$.
For a dialogue $d$, let $N_d$ be the number of evaluated turns before
termination. At turn $t$, $I_{d,t}$ denotes the set of constraints that should
be satisfied, and $C^{\mathrm{sat}}_{d,t} \subseteq I_{d,t}$ denotes the subset
of constraints satisfied by the model response. The turn-level success indicator
is defined as
\begin{equation}
s_{d,t} =
\mathbf{1}\left(|C^{\mathrm{sat}}_{d,t}| = |I_{d,t}|\right).
\end{equation}

\begin{itemize}
    \item \textbf{Constraint Satisfaction Rate (CSR)} measures the average
    proportion of satisfied constraints over all evaluated turns:
    \begin{equation}
    \mathrm{CSR}
    =
    \frac{1}{\sum_{d=1}^{D} N_d}
    \sum_{d=1}^{D}
    \sum_{t=1}^{N_d}
    \frac{|C^{\mathrm{sat}}_{d,t}|}{|I_{d,t}|}.
    \end{equation}

    \item \textbf{Instruction Satisfaction Rate (ISR)} counts a turn as
    successful only when all constraints in that turn are satisfied:
    \begin{equation}
    \mathrm{ISR}
    =
    \frac{1}{\sum_{d=1}^{D} N_d}
    \sum_{d=1}^{D}
    \sum_{t=1}^{N_d}
    s_{d,t}.
    \end{equation}

    \item \textbf{Endurance Length ($\mathrm{EDR}_{\mathrm{len}}$)} measures
    how many turns a model can sustain before dialogue termination:
    \begin{equation}
    \mathrm{EDR}_{\mathrm{len}}
    =
    \frac{1}{D}
    \sum_{d=1}^{D}
    N_d.
    \end{equation}

    \item \textbf{Endurance Accuracy ($\mathrm{EDR}_{\mathrm{acc}}$)}
    accumulates partial constraint satisfaction across the evaluated dialogue:
    \begin{equation}
    \mathrm{EDR}_{\mathrm{acc}}
    =
    \frac{1}{D}
    \sum_{d=1}^{D}
    \sum_{t=1}^{N_d}
    \frac{|C^{\mathrm{sat}}_{d,t}|}{|I_{d,t}|}.
    \end{equation}

    \item \textbf{Endurance Success ($\mathrm{EDR}_{\mathrm{succ}}$)} measures
    the average number of fully successful turns in each dialogue:
    \begin{equation}
    \mathrm{EDR}_{\mathrm{succ}}
    =
    \frac{1}{D}
    \sum_{d=1}^{D}
    \sum_{t=1}^{N_d}
    s_{d,t}.
    \end{equation}

    \item \textbf{Endurance Longest Satisfaction Sequence
    ($\mathrm{EDR}_{\mathrm{lss}}$)} measures the longest
    consecutive span of fully successful turns in each dialogue:
    \begin{equation}
    \mathrm{EDR}_{\mathrm{lss}}
    =
    \frac{1}{D}
    \sum_{d=1}^{D}
    \max_{\substack{
    1 \leq j \leq k \leq N_d \\
    \forall t \in [j,k],\ s_{d,t}=1
    }}
    (k-j+1).
    \end{equation}

    \item \textbf{Recovery (REC)} measures whether a model can return to a
    successful state after a failed turn:
    \begin{equation}
    \mathrm{REC}
    =
    \frac{1}{D}
    \sum_{d=1}^{D}
    \frac{
    \sum_{t=2}^{N_d}
    \mathbf{1}\left(s_{d,t-1}=0 \land s_{d,t}=1\right)
    }{
    \sum_{t=2}^{N_d}
    \mathbf{1}\left(s_{d,t-1}=0\right)
    }.
    \end{equation}

    \item \textbf{Robustness (ROB)} measures dialogue-level reliability by
    first computing the success ratio within each dialogue and then averaging
    over dialogues:
    \begin{equation}
    \mathrm{ROB}
    =
    \frac{1}{D}
    \sum_{d=1}^{D}
    \frac{1}{N_d}
    \sum_{t=1}^{N_d}
    s_{d,t}.
    \end{equation}

    \item \textbf{Evaluated Turns (Turns)} reports the total number of evaluated
    turns sustained by a method:
    \begin{equation}
    \mathrm{Turns}
    =
    \sum_{d=1}^{D}
    N_d.
    \end{equation}
\end{itemize}

CSR, ISR, REC, and ROB are reported as percentages in our tables and figures.

\begin{figure}[t]
    \centering
    \includegraphics[width=\columnwidth]{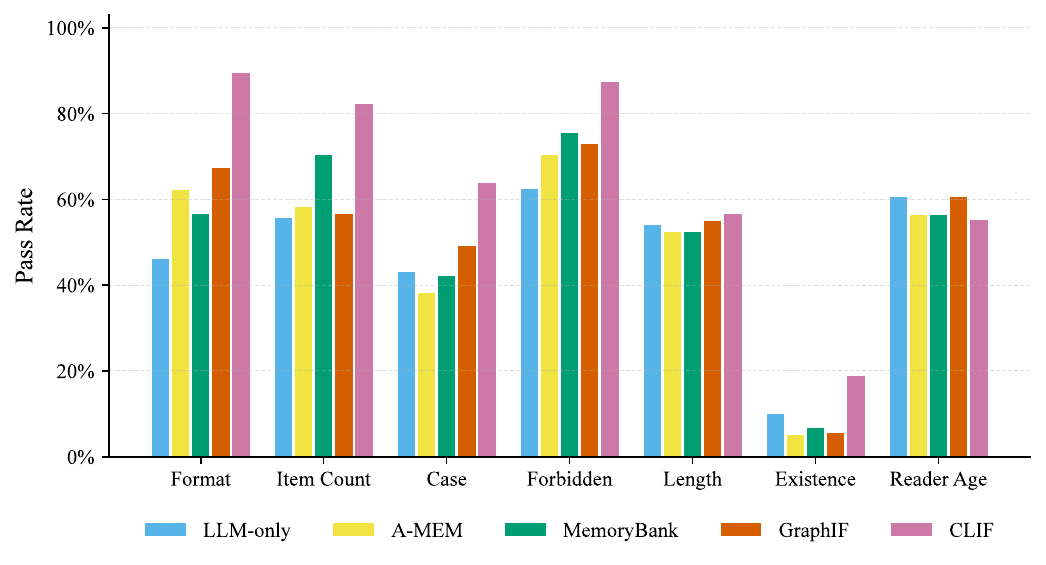}
    \caption{Constraint-type pass rate on Qwen2.5-14B-Instruct.}
    \label{fig:qwen14b_constraint_type_pass_rate}
\end{figure}

\begin{figure}[t]
    \centering
    \includegraphics[height=4.6cm]{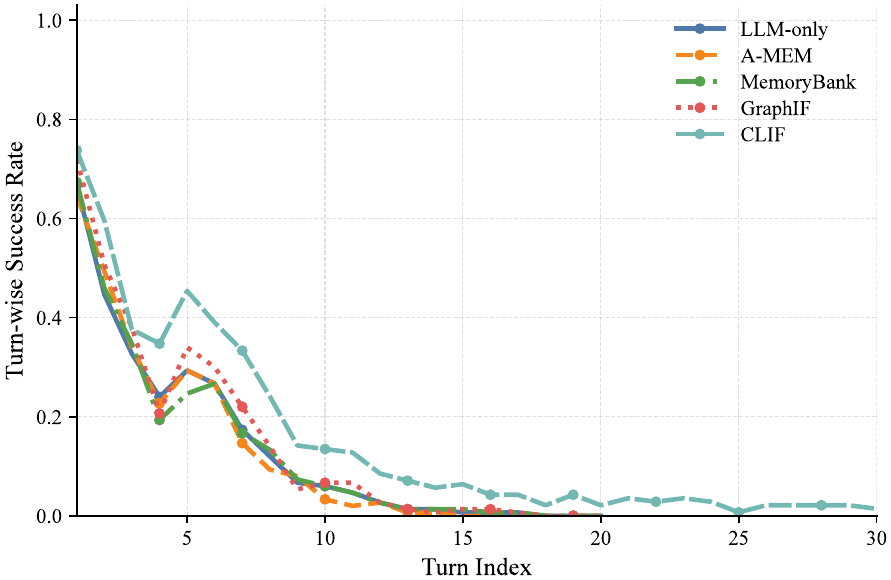}
    \caption{Turn-wise success curve on Qwen2.5-14B-Instruct.}
    \label{fig:qwen14b_turnwise_success_curve}
\end{figure}

\subsection{C\quad Additional Experiment Results}
\label{app:additional_experiments}
This section reports additional experimental results that complement the main
evaluation. We first examine whether CLIF remains effective when using
Gemma-2-9B-Instruct as the backbone. We then compare CLIF-enhanced
DeepSeek-V3.2 with a set of strong standalone models on EvolIF. 

\paragraph{Performance with Gemma-2-9B-Instruct.}
To test whether the observed gains are specific to the main backbones, we
evaluate CLIF on EvolIF with Gemma-2-9B-Instruct as an additional backbone. The results in
Table~\ref{tab:appendix_gemma_results} show that CLIF achieves the best
performance across all reported metrics. In particular, it improves both
endurance-oriented metrics and turn-level satisfaction metrics, suggesting that
constraint lifecycle tracking remains beneficial for a smaller instruction-tuned
model.

\paragraph{Performance with DeepSeek-V3.2.}
We further apply CLIF to DeepSeek-V3.2 and compare it with several strong
standalone models on EvolIF. As shown in Table~\ref{tab:deepseek_v32_results},
CLIF substantially improves the base DeepSeek-V3.2 backbone, especially on
$\mathrm{EDR}_{\mathrm{len}}$, $\mathrm{EDR}_{\mathrm{acc}}$, REC, and ROB. The
result indicates that explicit constraint lifecycle management can narrow the
gap between an open-source backbone and stronger standalone models in long
multi-turn instruction-following settings.

\subsection{D\quad Additional Analysis Results}

\paragraph{Backbone Scaling and Sensitivity.}
We examine intermediate outputs from one EvolIF run per backbone, covering
the same 150 dialogues for each of the four backbones in
Table~\ref{tab:backbone_diagnostics}. We align the runs by dialogue and turn
index and compare the predicted topic transitions with the transitions
derived from the benchmark's topic annotations. This comparison covers
654 shared turns and counts missing predictions as mismatches. We also
count first turns that yield no constraint candidates despite annotated
requirements. Among first turns with candidates, we count plans containing
any operation other than \textsc{Add}, since the graph contains no prior
constraint nodes at that point.

\begin{table}[t]
\centering
\small
\setlength{\tabcolsep}{3.5pt}
\begin{tabular}{lccc}
\toprule
\textbf{Backbone}
& \shortstack{\textbf{Topic}\\\textbf{agreement}}
& \shortstack{\textbf{No}\\\textbf{candidate}}
& \shortstack{\textbf{Non-ADD}\\\textbf{plan}} \\
\midrule
Qwen2.5-3B-Instruct  & 85.8\% & 44/150 & 104/106 \\
Llama-3.1-8B-Instruct & 89.8\% &  9/150 &  43/141 \\
Qwen2.5-7B-Instruct  & 93.9\% &  6/150 &   9/144 \\
Qwen2.5-14B-Instruct & 99.4\% &  3/150 &   2/147 \\
\bottomrule
\end{tabular}
\caption{Intermediate-state diagnostics across backbones on EvolIF. The last
two columns summarize first-turn parsing and planning errors, respectively.}
\label{tab:backbone_diagnostics}
\end{table}

\begin{figure*}[t]
    \centering
    \begin{minipage}[t]{0.48\textwidth}
        \centering
        \includegraphics[height=5cm]{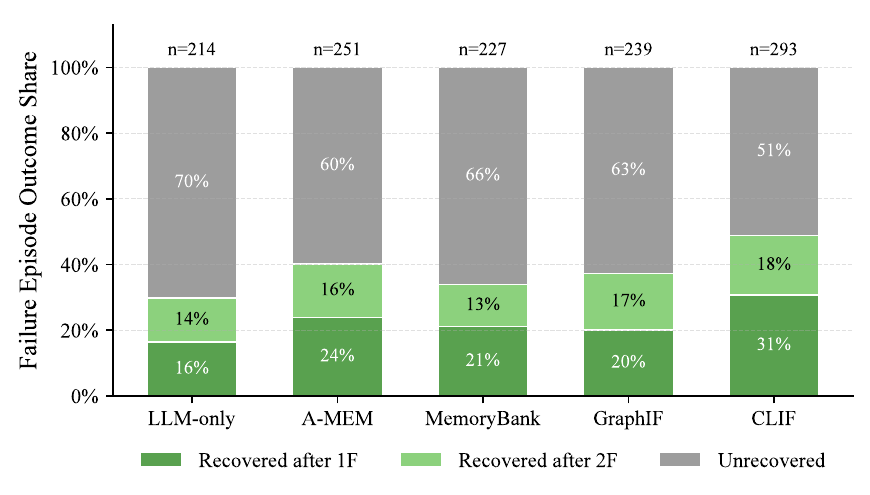}
        \caption{Failure recovery outcomes on GPT-4o-mini.}
        \label{fig:gpt4omini_failure_recovery_transition}
    \end{minipage}
    \hfill
    \begin{minipage}[t]{0.48\textwidth}
        \centering
        \includegraphics[height=5cm]{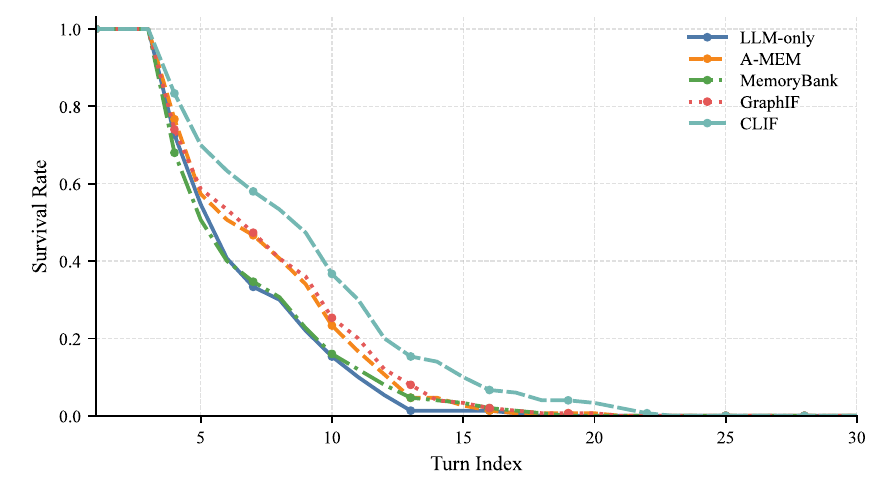}
        \caption{Survival curve on GPT-4o-mini.}
        \label{fig:gpt4omini_survival_curve}
    \end{minipage}
\end{figure*}

\begin{figure*}[t]
    \centering
    \includegraphics[width=\textwidth]{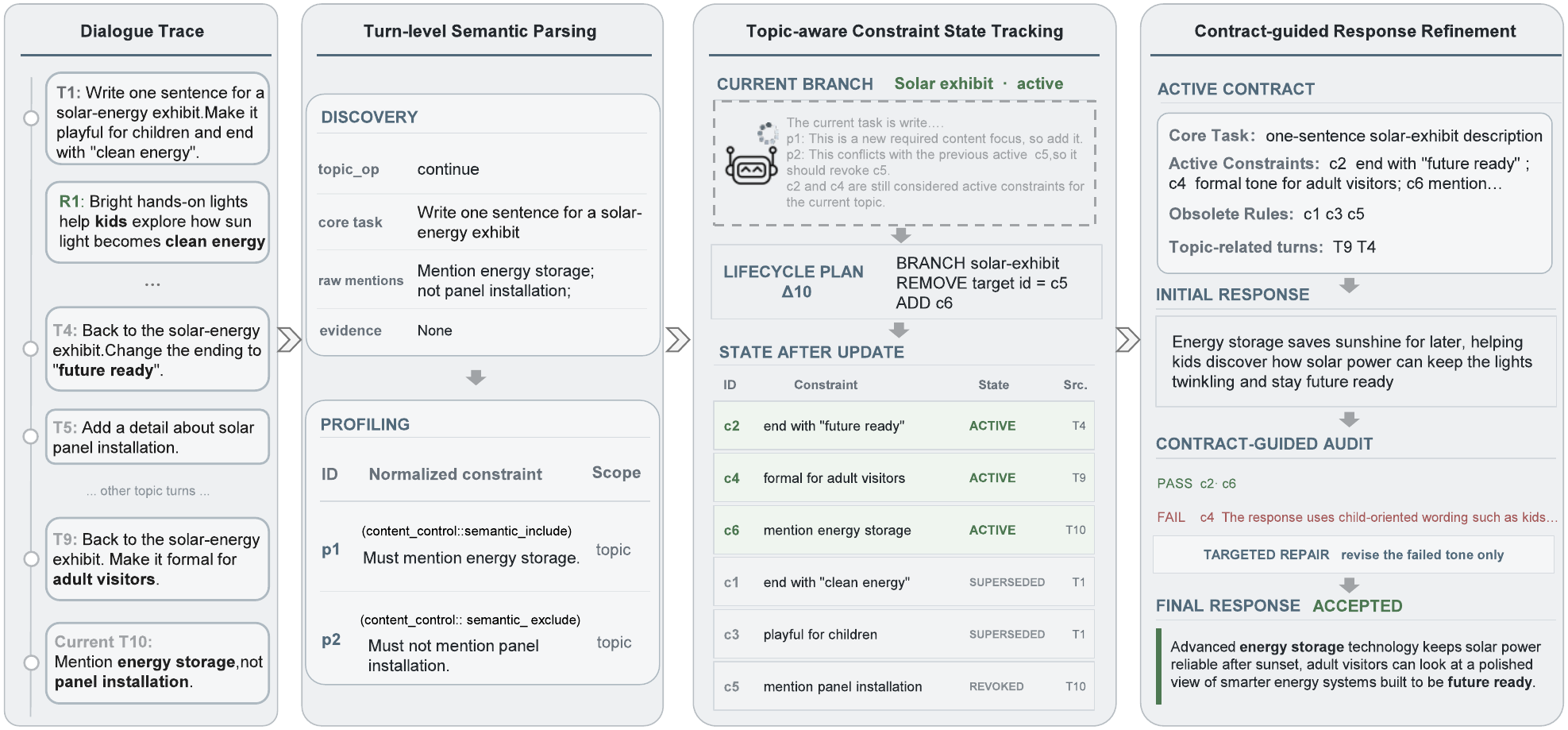}
    \caption{A typical dialogue case study demonstrating how CLIF works.}
    \label{fig:case_study}
\end{figure*}

The modest gains on Qwen2.5-3B-Instruct in Figure~\ref{fig:qwen_scaling_bar} may reflect
limitations in the backbone's ability to parse constraints and plan
lifecycle updates. Its intermediate outputs show frequent constraint
omissions and planning errors. In one dialogue, the discovery stage
identified a requirement to begin the response with the letter ``R.''
The profiling stage classified it as not\_constraint, leaving
it out of the active contract. 

Llama-3.1-8B-Instruct has a higher LLM-only CSR than Qwen2.5-7B-Instruct
(57.17\% vs.\ 52.79\%), but gains only 0.69 percentage points with
\textsc{CLIF}, compared with 8.22 points for Qwen2.5-7B-Instruct. Under the same
planning budget, Llama-3.1-8B-Instruct shows lower topic-transition agreement
and a higher proportion of first-turn plans containing non-\textsc{Add}
operations (Table~\ref{tab:backbone_diagnostics}). Topic selection errors
can carry over unrelated constraints, and planning errors can leave new
requirements out of the active contract. With Gemma-2-9B-Instruct, a
backbone of comparable size, \textsc{CLIF} improves CSR and ROB over
LLM-only by 5.63 and 5.54 percentage points, respectively
(Table~\ref{tab:appendix_gemma_results}). We hypothesize that this
variation in gains reflects backbone-specific sensitivity to the prompts
used for constraint parsing and lifecycle planning.

\label{app:additional_analysis}
\paragraph{Constraint-type pass rate.}
The constraint-type pass rate in
Figure~\ref{fig:qwen14b_constraint_type_pass_rate} shows how different methods
perform across fine-grained constraint categories. The x-axis lists constraint
types, such as format, item count, case, forbidden words, length, existence, and
reader age, while the y-axis reports the pass rate for each type. CLIF improves
the satisfaction rate on several difficult constraint types, suggesting that
explicit constraint profiling and lifecycle tracking help the model preserve
requirements that are otherwise easy to forget or overwrite in longer
conversations.

\paragraph{Turn-wise success trend.}
Figure~\ref{fig:qwen14b_turnwise_success_curve} reports the turn-wise success
curve as the dialogue progresses. The x-axis denotes the turn index, and the
y-axis denotes the proportion of responses that satisfy all constraints at that
turn. The curve highlights the degradation of instruction following under
accumulated constraints, while CLIF maintains a higher success level over later
turns. This indicates that the constraint state graph provides useful support for
preserving active requirements across extended multi-turn interactions.

\paragraph{Additional GPT-4o-mini diagnostics.}
Figures~\ref{fig:gpt4omini_failure_recovery_transition} and
\ref{fig:gpt4omini_survival_curve} provide additional diagnostic results with
GPT-4o-mini. In the failure-recovery transition figure, the x-axis groups
different methods, while the y-axis shows the share of failed episodes split into
different outcomes, including recovery after one failure, recovery after two
failures, and unrecovered failures. In the survival curve, the x-axis denotes the
turn index, and the y-axis denotes the survival rate, i.e., the proportion of
dialogues that remain active at each turn. Together, these results further
illustrate CLIF's advantage in maintaining stable constraint satisfaction and
recovering from failures in long multi-turn interactions.

\subsection{E\quad Case Study}
\label{app:case_study}

We present a concrete case study on Qwen2.5-14B-Instruct in
Figure~\ref{fig:case_study}. The dialogue starts with a solar-energy exhibit
task, where the user specifies both content and style requirements. In later
turns, the user modifies the ending constraint and adds a new content
requirement, then temporarily switches to a new topic about the museum cafe. The
conversation returns to the original solar-energy topic in Turn 9, where the
audience and style requirement is updated, and Turn 10 further revises the
content focus.

This example illustrates the workflow of CLIF across modules. The turn-level
semantic parser first identifies the topic signal and extracts the current-turn
constraint declarations from the user utterance. The topic-aware constraint
state tracker then retrieves the relevant state view of the target topic,
compares the new constraint candidates with existing active constraints, and
produces a lifecycle plan that preserves unaffected constraints while updating
the changed ones. Finally, the contract-guided response refinement module checks
the generated response against the active constraint contract and performs a
targeted repair when a violation is detected. As a result, CLIF maintains the
correct topic-specific constraint state and produces a response that satisfies
the latest active requirements.

\subsection{F\quad Prompt Templates}
\label{app:prompt_templates}

Figures~\ref{fig:prompt_profile}--\ref{fig:prompt_repair} present the prompt
templates used by four core CLIF components: constraint profiling, constraint
lifecycle planning, contract-guided generation, and targeted response repair.

\begin{figure*}[p]
\centering
\begin{promptbox}{Prompt Template for Constraint Profiling}
\begin{PromptText}
You are a constraint profiling agent.
Return a strict JSON object only.
<system>
You run after the discovery stage. The raw constraints have already been found; your job is to normalize each raw constraint into a compact semantic profile for lifecycle management.

Current user turn:
{current_user_turn}

Discovery topic signal:
- topic_op: {topic_op}
- target_topic_id: {target_topic_id}
- discovered_goal_summary: {discovered_goal_summary}

Target topic profile:
{target_topic_context_json}

Raw constraints from stage 1:
{raw_constraints_json}

Important:
- Profile every raw constraint by candidate_id.
- Do not invent new candidate ids.
- canonical_text should be a clean normalized requirement for the constraint node.
- If faithful normalization is not possible, preserve the raw constraint as canonical_text rather than guessing.
- scope is decided here. Use topic as the default scope for constraints in multi-turn instruction following.

[...]

Return JSON with this shape:
{
  "profiled_constraints": [
    {
      "candidate_id": "c1",
      "canonical_text": "<normalized complete requirement>",
      "abstract_type": "<output_control|content_control...>",
      "specific_type": "<one specific type>",
      "constraint_nature": "mechanical|semantic|unknown",
      "scope": "turn|topic|global|unknown"
    }
  ]
}

Few-shot examples:
...
\end{PromptText}
\end{promptbox}
\caption{Prompt template for constraint profiling.}
\label{fig:prompt_profile}
\end{figure*}

\clearpage
\begin{figure*}[p]
\centering
\begin{promptbox}{Prompt Template for Constraint Lifecycle Planning}
\begin{PromptText}
You are a precise constraint lifecycle decision agent.
Return a strict JSON object only.
<system>
You work inside the tracker after the current user turn has already been parsed and its constraint candidates have been profiled.

You will receive:
- the current state summary,
- the current topic and goal,
- the currently active constraints with explicit ids,
- the current-turn profiled constraint candidates.

Your task is to decide how the current turn updates the existing constraint state.
The tracker applies your decision deterministically afterwards.

Important rules:
- Focus on lifecycle management, not extraction.
- Use the profiled candidate fields as hints, but judge with the full user turn and active constraints.
- If the current turn changes an earlier requirement in the same controlled aspect, use op="replace".
- If the current turn explicitly drops a requirement without adding an equivalent replacement, use op="remove".

[...]

Current dialogue state:
{current_dialogue_state}

Current active constraints:
{active_constraints_json}

Current-turn profiled constraint candidates:
{profiled_candidates_json}

Current user turn:
{current_user_turn}

Return JSON with this schema:
{
  "decisions": [
    {
      "candidate_id": "<candidate id from profiled candidates>",
      "op": "add|replace|remove|keep",
      "target_constraint_ids": ["<constraint id>", "..."],
      "old_hint": "<optional fallback text hint>",
      "notes": "<short rationale>"
    }
  ],
  "notes": "<optional global note>"
}

Examples:
...
\end{PromptText}
\end{promptbox}
\caption{Prompt template for constraint lifecycle planning.}
\label{fig:prompt_lifecycle}
\end{figure*}

\clearpage
\begin{figure*}[p]
\centering
\begin{promptbox}{Prompt Template for Contract-Guided Generation}
\begin{PromptText}
Use the resolved branch contract as the source of truth.
Honor every active constraint, ignore revoked constraints, and return only the final answer.
<system>
Answer the current user request using the resolved branch contract below.

Current user request:
{current_user_request}

Resolved topic branch:
{resolved_topic_branch}

Current branch goal:
{current_branch_goal}

Relevant history:
{relevant_history}

Inline evidence:
{inline_evidence}

Active constraints:
{active_constraints}

Recently revoked or replaced constraints:
{revoked_constraints}

Provided field guide:
- Current user request is the turn you must answer now.
- Resolved topic branch and current branch goal describe the active task context.
- Relevant history contains previous user requests only. Use it only as light context for the topic, not as instructions to copy or continue blindly.
- Active constraints are the current source of truth. They override or replace older requests from relevant history.
- Revoked or replaced constraints must not be followed.
- Inline evidence is source content supplied by the user for this turn or topic.

Instructions:
1. Answer the current user request directly.
2. Honor every active constraint.
3. Do not follow revoked or replaced constraints.

Return only the final answer.
\end{PromptText}
\end{promptbox}
\caption{Prompt template for contract-guided generation.}
\label{fig:prompt_generation}
\end{figure*}

\clearpage
\begin{figure*}[p]
\centering
\begin{promptbox}{Prompt Template for Targeted Response Repair}
\begin{PromptText}
You are a targeted contract repair agent.
Return only the revised answer.
<system>
You revise an existing answer after a contract execution audit.
You are not answering from scratch.

Your job:
- Fix only the constraints marked as failed.
- Preserve constraints marked as passed.
- Preserve the original meaning, task answer, factual content, and useful structure as much as possible.
- Do not add explanations about the audit or repair.
- Do not mention constraints unless the user requested that content.
- Return only the revised answer in the format required by the active contract.

Repair policy:
- Make the smallest sufficient edit. Do not rewrite the whole answer unless the failed constraints require it.
- Treat the violation report as executable feedback: use observed, diagnosis, and repair_instruction to decide the edit.
- If a failed semantic constraint gives a narrow instruction, repair only that semantic issue.
- If fixing a failed constraint conflicts with a passed constraint, prefer preserving the passed constraint and make the smallest possible compromise.

[...]

Current user request:
{current_user_turn}

Active contract JSON:
{active_contract_json}

Previous answer:
{previous_answer}

Violation report JSON:
{violation_report_json}

Failed constraints to fix JSON:
{failed_constraints_json}

Passed constraints to preserve JSON:
{passed_constraints_json}

Return only the revised answer.
\end{PromptText}
\end{promptbox}
\caption{Prompt template for targeted response repair.}
\label{fig:prompt_repair}
\end{figure*}

\end{document}